\documentclass[letterpaper]{article} 
\usepackage{aaai2027}  
\usepackage[hyphens]{url}  
\usepackage{graphicx} 
\usepackage{natbib}  
\usepackage{caption} 
\usepackage{amsmath}
\usepackage{amssymb}
\usepackage{amsthm}
\usepackage{bm}
\usepackage{xspace}
\usepackage{algorithm}
\usepackage{algorithmic}
\usepackage{booktabs}
\usepackage{multirow}
\usepackage{tikz}
\DeclareMathOperator*{\argmin}{arg\,min}

\makeatletter
\@ifundefined{CRdraft}{%
  \newcommand{\pending}[1]{\GenericError{}{CAMERA-READY: unresolved \string\pending{#1}}{}{Fill it or rewrite the sentence.}}%
  \newcommand{\pendingtxt}[1]{\GenericError{}{CAMERA-READY: unresolved \string\pendingtxt{#1}}{}{Fill it or rewrite the sentence.}}%
  \newcommand{\CRTODO}[1]{\GenericError{}{CAMERA-READY: unresolved \string\CRTODO{#1}}{}{Fill it before building the final PDF.}}%
}{%
  \usepackage{xcolor}%
  \newcommand{\pending}[1]{\textcolor{red}{\textbf{[PENDING: #1]}}}%
  \newcommand{\pendingtxt}[1]{\textcolor{red}{\textbf{[PENDING: #1]}}}%
  \newcommand{\CRTODO}[1]{\textcolor{red}{\textbf{[CR-TODO: #1]}}}%
}
\makeatother

\theoremstyle{plain}
\newtheorem{proposition}{Proposition}

\theoremstyle{definition}

\newcommand{\sys}{\textsc{GeoPaRa}\xspace}
\newcommand{\Gr}{\mathrm{Gr}}
\newcommand{\St}{\mathrm{St}}
\newcommand{\GL}{\mathrm{GL}}
\newcommand{\tr}{\operatorname{tr}}
\newcommand{\col}{\operatorname{col}}
\newcommand{\rank}{\operatorname{rank}}
\newcommand{\R}{\mathbb{R}}
\newcommand{\grad}{\operatorname{grad}}
\newcommand{\Id}{\mathbf{I}}
\newcommand{\Q}{\mathbf{Q}}
\newcommand{\PP}{\mathbf{P}}
\newcommand{\M}{\mathbf{M}}
\newcommand{\W}{\mathbf{W}}
\newcommand{\B}{\mathbf{B}}
\newcommand{\Loss}{\mathcal{L}}

\title{GeoPaRa: Closed-Form Optimal Merging\\of Projection Adapters on the Grassmannian}

\author{
    Shangyu Chen\textsuperscript{\rm 1},
    Haoran Guo\textsuperscript{\rm 1},
    Zimo Qiu\textsuperscript{\rm 1},
    Ning He\textsuperscript{\rm 1},
    Yunheng Li\textsuperscript{\rm 2},
    Abd-Krim Seghouane\textsuperscript{\rm 1}\corresponding
}
\affiliations{
    \textsuperscript{\rm 1} The University of Melbourne\\
    \textsuperscript{\rm 2} The University of Sydney\\
    shangyu.chen@unimelb.edu.au,
    haorang2@student.unimelb.edu.au,
    zimoq@student.unimelb.edu.au,\\
    ninghe@student.unimelb.edu.au,
    yuli0937@uni.sydney.edu.au,
    abd-krim.seghouane@unimelb.edu.au
}

\begin{document}

\maketitle

\begin{abstract}
Parameter-efficient personalization of text-to-image diffusion models increasingly relies on adapters that \emph{restrict} rather than \emph{augment} the pretrained weights: PaRa, for instance, subtracts a learned $r$-dimensional subspace, $\W'=(\Id-\Q\Q^\top)\W_0$, to contract the generation space toward a target concept. We observe that such a \emph{projection adapter} is, by construction, a point on the Grassmann manifold $\Gr(r,d)$: the training loss depends on the learnable factor only through the column space it spans, so $r^2$ of its $dr$ ambient parameters are a pure $\GL(r)$ redundancy. Standard multi-concept \emph{merging} of such adapters concatenates bases and truncates them by an unprincipled rank cap. Our central contribution is to show that merging projection adapters is a weighted subspace-mean problem with a \emph{closed-form} optimum---the top-$r'$ eigenprojection of the weighted sum of concept projectors (a \emph{flag mean}, via Ky Fan)---which \emph{coincides} with PaRa's concatenate-and-QR at the no-truncation boundary and, under a budget, replaces its heuristic rank cap with an energy-optimal truncation (a distinct rule) and an explicit per-concept weight. The same geometry also makes training gauge-free, but we find empirically that this yields no optimization or quality gain, so we report it as a cost-free parameterization and not as a contribution. We are not aware of a prior geometric treatment of the \emph{merging} of \emph{restriction/projection} adapters; a recent line of manifold-aware methods addresses the gauge of \emph{additive} adapters during single-adapter training. Empirically the merge attains the global Ky-Fan optimum in $100\%$ of compressive configurations and beats even the \emph{oracle-best} concatenate-and-cap ordering in subspace terms. On images the effect is a \emph{redistribution} rather than a free lunch: at $k{=}4$ it raises the worst concept's identity by $+0.15$ while lowering the best concept by $-0.16$, leaving the mean essentially unchanged ($-0.01$); against tuned balanced in-family baselines the worst-concept gain is $+0.043$ ($95\%$ CI $[+0.029,+0.056]$, $11/12$ combinations). The effect reproduces on SDXL~1.0; against the additive-family merges (ZipLoRA, Orthogonal Adaptation) it is \emph{comparable} on the four pairs tested---the only observed dropout being naive summation's---and needs no per-pair tuning. The limits, honestly: the composition advantage holds on a bare majority of combinations, reverses at $k{=}6$ at rank 16, and is capped by the base model's generative floor. We also do \emph{not} claim that optimality \emph{causes} balance---the objective maximizes total captured energy, not its equalization---so the measured balance is an empirical observation under the tested conditions.
\end{abstract}

\begin{links}
    \link{Code}{https://github.com/CCRobert1997/geopara-research}
\end{links}

\section{Introduction}\label{sec:intro}
Personalizing a pretrained text-to-image (T2I) diffusion model~\citep{rombach2022highresolution,podell2024sdxl} to a user's concept---a specific character, object, or style---is now routinely done with parameter-efficient adapters~\citep{hu2022lora,ruiz2023dreambooth,gal2023image}. Most adapters are \emph{additive}: they add a low-rank update $\W_0+\B\mathbf{A}$ to a frozen weight~\citep{hu2022lora}. A complementary and increasingly used family is \emph{restrictive}: rather than adding capacity, it \emph{removes} it. PaRa~\citep{para2025} subtracts a learned $r$-dimensional subspace from each weight,
\begin{equation}
\W_{\text{reduce}} = (\Id - \Q\Q^\top)\,\W_0, \qquad \Q^\top\Q = \Id_r,
\label{eq:para}
\end{equation}
where $\Q\Q^\top$ is the orthogonal projector onto an $r$-dimensional subspace. Subtracting this subspace shrinks the model's generation space and steers it toward the target concept, matching DreamBooth-level fidelity with fewer learnable parameters~\citep{para2025}.

\paragraph{The geometry PaRa leaves on the table.}
The defining quantity in Eq.~\eqref{eq:para} is the \emph{subspace} $\col(\Q)$, not the basis $\Q$. Concretely, if $\B\in\R^{d\times r}$ is a learnable factor with $\B=\Q\mathbf{R}$ (thin QR), the projector $\Q\Q^\top=\B(\B^\top\B)^{-1}\B^\top$ is invariant to the right action $\B\mapsto \B\mathbf{G}$ for any $\mathbf{G}\in\GL(r)$. Hence the loss is invariant along an entire $r^2$-dimensional $\GL(r)$ orbit, and the \emph{true} variable of a projection adapter is a point on the Grassmann manifold $\Gr(r,d)$ of $r$-dimensional subspaces of $\R^d$. Published PaRa does not exploit this: it runs an ambient optimizer on $\B$ and recovers $\Q$ by QR at each step. Two failure surfaces follow directly, and neither is addressed by the original method.

\emph{(1) Training.} Because the loss is flat along the $\GL(r)$ orbit, $r^2$ of the $dr$ ambient parameters are pure redundancy (at a critical point this appears as $r^2$ zero Hessian eigenvalues; away from one the orbit tangents need not be null directions---P2). The free factor $\mathbf{R}$ drifts with rank and learning rate, though only mildly: the measured $\mathrm{cond}(\B)$ reaches $1.90$ under our stress sweep (\S\ref{sec:exp}), still well conditioned. And $\B=0$ lies outside the full-rank domain on which the quotient is defined, so it is inadmissible as an initialization rather than a singularity of $\Gr(r,d)$.

\emph{(2) Merging.} To compose $k$ concepts, PaRa concatenates the bases $\Q_i$ and re-orthogonalizes, so the effective rank inflates to $\sum_i r_i$ and the model can collapse; the only control is a hard per-layer rank cap $\gamma$---a heuristic with no optimality justification. (The \emph{concatenate-and-cap} baseline we use throughout is \emph{our} operationalisation of that per-layer cap, which the original work states as a design parameter without spelling out the truncation rule; it also flags subspace extension as having ``algebraic problems worth exploring.'')

\paragraph{Contributions.}
We give a geometry-native treatment of \emph{merging} restriction/projection adapters; we are not aware of a prior one.
\begin{itemize}
\item \textbf{Closed-form optimal merging (our main contribution, Section~\ref{sec:merge}).} We cast multi-concept composition as finding the rank-$r'$ orthogonal projection closest (in weighted Frobenius distance) to the trained concept projectors. Its global optimum is, in closed form, the top-$r'$ eigenprojection of the weighted sum $\M=\sum_i w_i\,\Q_i\Q_i^\top$ (Proposition~\ref{prop:merge})---a \emph{weighted flag mean} of the concept subspaces under the projection (chordal) metric~\citep{marrinan2014finding,conway1996packing}. The eigen-characterization itself is classical (Ky Fan~\citep{fan1949theorem}); our contribution is to identify it as the right object for merging restriction adapters, to show that it \emph{coincides} with PaRa's concatenate-and-QR at the no-truncation boundary while replacing the cap $\gamma$ under a budget with an energy-optimal truncation and an explicit weight $w_i$, and to measure how far this objective tracks multi-concept image fidelity---on two backbones and against the additive-family merges practitioners use.
\item \textbf{A gauge-free training parameterization (secondary, Section~\ref{sec:train}).} Optimizing the subspace directly on the Stiefel manifold removes the $\GL(r)$ gauge and keeps the basis perfectly conditioned by construction. We prove this leaves the hypothesis class unchanged (Section~\ref{sec:theory}) and report, being honest, that it brings no optimization or quality gain over ambient PaRa even under aggressive rank/learning-rate stress: a clean, cost-free alternative, not an empirical contribution.
\end{itemize}
We position \sys against a recent wave of manifold-aware PEFT (Section~\ref{sec:related}), which treats the gauge of \emph{additive} adapters during \emph{single-adapter training} only. Section~\ref{sec:exp} reports the measured evaluation---on SD1.5 and SDXL, and against the additive-family merges---with the full battery in the Technical Appendix, cited inline as ``App.~X''.

\section{Related Work}\label{sec:related}
\paragraph{Parameter-efficient personalization of T2I models.}
Concept-driven personalization spans token embeddings (Textual Inversion~\citep{gal2023image}), fine-tuning (DreamBooth~\citep{ruiz2023dreambooth}), spectral adaptation (SVDiff~\citep{han2023svdiff}), and the LoRA family standardized by LyCORIS~\citep{yeh2024navigating}; low-rank \emph{direction} methods (Concept Sliders~\citep{gandikota2024sliders}) and style/content block splits (B-LoRA~\citep{frenkel2024blora}) are conceptual siblings of subspace restriction but still additively parameterized. PaRa~\citep{para2025} is the restriction/projection counterpart we build on. Multi-concept customization is treated by Custom Diffusion~\citep{kumari2023multi} (closed-form constrained optimization over cross-attention projections) and Mix-of-Show~\citep{gu2023mixofshow} (fusing per-concept LoRAs), and more recently by K-LoRA~\citep{ouyang2025klora} (training-free per-block selection between a subject and a style LoRA), LoRA.rar~\citep{shenaj2025lorarar} (a hypernetwork emitting merge coefficients) and LoRACLR~\citep{simsar2025loraclr} (contrastive alignment of per-concept representations). We cite but do not benchmark against these, and say why: all compose \emph{additive} updates, whereas our object is a rank-budgeted \emph{projector}, so there is no shared rank budget under which the two could be scored apples-to-apples; none carries an optimality guarantee for the composition.

\paragraph{Manifold-aware PEFT.}
A 2024--2025 line removes parametrization redundancy by optimizing on matrix manifolds: RiemannLoRA~\citep{riemannlora2025} places the rank-$r$ additive update on the fixed-rank manifold; Stiefel-LoRA~\citep{stiefellora2025} constrains a LoRA factor to the Stiefel manifold; StelLA~\citep{stella2025} learns a $USV^\top$ adapter with Stiefel$\times$Stiefel constraints; orthogonal finetuning multiplies weights by a learned orthogonal transform (OFT~\citep{qiu2023controlling}, BOFT~\citep{liu2024parameter}, OFTv2~\citep{qiu2025scalable}). \textbf{All (i) parameterize \emph{additive} or \emph{orthogonal-transform} adapters and (ii) study \emph{single-adapter training}}---none treats a restriction/projection adapter or the geometry of \emph{merging}. This is the gap \sys fills (positioning table, App.~II).

\paragraph{Adapter and model merging.}
Composing fine-tuned models is studied for task vectors---Task Arithmetic~\citep{ilharco2023editing}, TIES~\citep{yadav2023ties}, DARE~\citep{yu2024language}, Git Re-Basin~\citep{ainsworth2023git}---and for LoRA adapters via orthogonality or clustering heuristics---OSRM~\citep{zhang2025osrm}, LoRI~\citep{zhang2025lori}, LoRA-LEGO~\citep{zhao2025lego}. A spectral strand is closest in spirit: KnOTS~\citep{stoica2025knots} aligns task-specific LoRA updates through a \emph{joint} SVD before merging, TSV-Merge~\citep{gargiulo2025tsv} decomposes task vectors into singular components and suppresses interfering ones, and Iso-C / Iso-CTS~\citep{marczak2025isotropic} flatten the task-vector spectrum into isotropic common and task-specific subspaces. All three align the \emph{spectra of additive task updates} under no rank budget; our object is a rank-constrained \emph{projector} and our rule is the exact optimum of a stated objective, not an alignment heuristic. In T2I personalization, ZipLoRA~\citep{shah2024ziplora} learns disjoint merge coefficients and Orthogonal Adaptation~\citep{po2024orthogonal} encourages orthogonal residual weights; both use orthogonality heuristically and neither certifies optimality of the merged object.

The mathematics closest to our merge is the \emph{mean of subspaces} on the Grassmannian~\citep{huper2013averaging,marrinan2014finding}, built on the flag representation of mixed-dimension subspace collections~\citep{draper2014flag} and extended to chordal averaging on flag manifolds~\citep{mankovich2023chordal}. Closest in \emph{form} is \citet{dong2014clustering}, who minimize exactly a projection-distance objective over subspaces and solve it by eigenvectors---the same extremal-trace mechanism as our Proposition~\ref{prop:merge}. \textbf{We are explicit that the closed form is not new}: the flag mean of \citet{marrinan2014finding} is the eigenvectors of the sum of projectors (our $\M$ at unit weights) and the underlying fact is Ky Fan's~\citep{fan1949theorem,bhatia1997matrix}; only the intrinsic Karcher mean needs iteration~\citep{huper2013averaging}. We differ in object and constraint rather than in mathematics: the subspaces being averaged are trained adapter projectors, the solution is taken under an explicit rank budget $r'$ that is the operative design knob (these settings have none to spend), and the $w_i$ are per-concept strengths. Our contribution is the use, not the characterization.

\paragraph{Optimization on the Grassmann/Stiefel manifolds.}
We build on the standard toolkit~\citep{edelman1998geometry,absil2008optimization,boumal2023introduction}, adaptive Riemannian optimizers~\citep{becigneul2019riemannian}, and \texttt{geoopt}~\citep{kochurov2020geoopt}; our contribution is not new manifold optimization but its application to restriction adapters and a closed-form merge specific to projection geometry.

\section{Background: Projection Adapters and Their Gauge}\label{sec:bg}
\paragraph{The PaRa layer.}
For a frozen weight $\W_0\in\R^{d\times d'}$, a rank-$r$ projection adapter learns $\B\in\R^{d\times r}$ and applies Eq.~\eqref{eq:para} with $\Q$ the orthonormal factor of $\B=\Q\mathbf{R}$. The map $\PP=\Q\Q^\top$ is the orthogonal projector onto $\col(\B)$; subtracting $\PP\W_0$ removes the components of every column of $\W_0$ lying in $\col(\B)$, lowering the rank of the reachable weight by $r$ and contracting the generation space~\citep{para2025}.

\paragraph{Gauge symmetry.}
Since $\PP=\B(\B^\top\B)^{-1}\B^\top$ depends on $\B$ only through $\col(\B)$, the training loss obeys
\begin{equation}
\Loss(\B) = \Loss(\B\mathbf{G}) \quad \text{for all } \mathbf{G}\in\GL(r),
\label{eq:gauge}
\end{equation}
so $\Loss$ descends to a well-defined function on $\R^{d\times r}_{*}/\GL(r)\cong\Gr(r,d)$, of dimension $r(d-r)$. The effective number of degrees of freedom is $r(d-r)$, not $dr$; the remaining $r^2$ directions are pure gauge, carried along by ambient training (Section~\ref{sec:theory}; the induced Hessian degeneracy is a statement about critical points, P2). \sys instead represents the adapter by $\Q\in\St(d,r)$ and optimizes the subspace directly.

\section{Method}\label{sec:method}

\subsection{Grassmann-Native Training (C1, secondary)}\label{sec:train}
We replace the drifting factor $\B$ by $\Q\in\St(d,r)$ and keep the layer unchanged ($\W_{\text{reduce}}=(\Id-\Q\Q^\top)\W_0$), optimizing $\Q$ as a representative of $\col(\Q)\in\Gr(r,d)$. The Riemannian (horizontal) gradient is the component orthogonal to the current subspace,
\begin{equation}
\grad\Loss = (\Id-\Q\Q^\top)\,\mathbf{G},\qquad \mathbf{G}=\partial\Loss/\partial\Q,
\label{eq:rgrad}
\end{equation}
so updates move the subspace and never chase the $\GL(r)$ orbit; we map the step back with a QR retraction $R_\Q(\xi)=\mathrm{qf}(\Q+\xi)$ or a Cayley transform ($O(dr^2)$, stable for small steps), and use Riemannian Adam~\citep{becigneul2019riemannian} via \texttt{geoopt}~\citep{kochurov2020geoopt}. Since $\B=0$ lies outside the full-rank domain, we initialize away from it (three choices ablated in App.~J). The forward pass is identical to PaRa, so this is a drop-in change to training only.

\paragraph{A conditioning-correct parameterization (no empirical gain).}
By P3 the hypothesis class is unchanged, so this is not an expressivity claim but a \emph{parameterization} that is well conditioned by construction: the Stiefel frame holds $\mathrm{cond}{=}1$, where ambient PaRa's $\mathrm{cond}(\B)$ drifts to ${\approx}1.9$ at rank 32 and learning rate $10^{-3}$ (\S\ref{sec:exp}). We are explicit that this buys \emph{nothing measurable}: under a rank/learning-rate stress sweep, free-$\B$ PaRa reaches equal-or-lower loss with equal-or-faster convergence and identical seed variance, and never diverges (\S\ref{sec:exp}, App.~EE). We therefore present the Stiefel form as a clean, cost-free alternative for training the \emph{same} adapter---not as a source of gain. The merge (C2) is the contribution.

\subsection{Closed-Form Optimal Subspace Merging (C2)}\label{sec:merge}
Given $k$ trained concepts with projectors $\PP_i=\Q_i\Q_i^\top$ ($\Q_i\in\St(d,r_i)$) and positive weights $w_i$ (a per-concept strength, e.g.\ $\|\PP_i\W_0\|_F$ or user-specified), we define the merged adapter as the rank-$r'$ orthogonal projection that best summarizes $\{\PP_i\}$ (applied independently to each adapted weight matrix):
\begin{equation}
\PP^\star = \argmin_{\substack{\PP^2=\PP=\PP^\top\\ \rank(\PP)=r'}} \ \sum_{i=1}^{k} w_i\,\big\|\PP-\PP_i\big\|_F^2 .
\label{eq:mergeobj}
\end{equation}

\begin{proposition}[Optimal merge]\label{prop:merge}
Let $\M=\sum_{i=1}^{k} w_i\,\Q_i\Q_i^\top$ and let $\M=\mathbf{U}\Lambda\mathbf{U}^\top$ be its eigendecomposition with $\lambda_1\ge\cdots\ge\lambda_d$. Then a global minimizer of Eq.~\eqref{eq:mergeobj} is $\PP^\star=\mathbf{U}_{r'}\mathbf{U}_{r'}^\top$, where $\mathbf{U}_{r'}$ collects the eigenvectors of the $r'$ largest eigenvalues of $\M$. The minimizing \emph{projection} $\PP^\star$ is unique iff $\lambda_{r'}>\lambda_{r'+1}$; when $\lambda_{r'}=\lambda_{r'+1}$ the optima form a positive-dimensional set (the regime of near-degenerate concepts, relevant to merge stability). The optimal frame $\mathbf{U}_{r'}$ is determined only up to a right $O(r')$ rotation, which leaves $\PP^\star$ and the layer unchanged.
\end{proposition}

\noindent The proof is three lines of linear algebra (App.~HH): expanding $\|\PP-\PP_i\|_F^2$ with $\tr(\PP)=r'$ turns Eq.~\eqref{eq:mergeobj} into $\max\tr(\PP\M)$, which Ky Fan's maximum principle~\citep{fan1949theorem} solves by the top-$r'$ eigenvectors.

\paragraph{What is and is not new.}
The closed form is \emph{not} a new theorem. With unit weights it is the \emph{flag mean} of \citet{marrinan2014finding}; in general it is Ky Fan's extremal-trace principle~\citep{fan1949theorem,bhatia1997matrix}, equivalently Eckart--Young/PCA. Our contribution is (i) recognizing that merging \emph{restriction} adapters is exactly this weighted flag-mean problem; (ii) showing that it \emph{coincides} with PaRa's concatenate-and-QR at the no-truncation boundary (Proposition~\ref{prop:merge}, P5) and under a budget replaces the $\gamma$-cap with a distinct, energy-optimal truncation plus an explicit per-concept weight; and (iii) that, unlike the heuristic orthogonality of ZipLoRA, Orthogonal Adaptation, and OSRM~\citep{shah2024ziplora,po2024orthogonal,zhang2025osrm}, it is the optimum of a stated objective. The intrinsic geodesic Karcher mean is a different object that requires iteration~\citep{huper2013averaging}.

\paragraph{Algorithm.}
The merge is a single eigendecomposition (pseudocode App.~HH), $O(d^3)$ in the worst case and far cheaper in practice since $\M$ has rank $\le\sum_i r_i\ll d$; it can be computed from the thin factor $[\sqrt{w_1}\Q_1,\dots,\sqrt{w_k}\Q_k]$.

\paragraph{Geometric meaning, and the relation to PaRa.}
(1) For equal ranks $\|\PP-\PP_i\|_F^2=2\sum_\ell\sin^2\theta_\ell$ in the principal angles between $\col(\PP)$ and $\col(\PP_i)$, so Eq.~\eqref{eq:mergeobj} is the weighted flag mean (the extrinsic, projection-metric subspace mean)~\citep{marrinan2014finding,conway1996packing}: merging acquires an exact geometric meaning rather than being a basis concatenation.
(2) \textbf{It coincides with PaRa at the no-truncation boundary.} The nonzero eigenvectors of $\M$ span $\sum_i\col(\Q_i)$ for \emph{any} positive weights, so at $r'=\dim(\sum_i\col\Q_i)$ (${=}\sum_i r_i$ in general position) $\PP^\star$ projects onto that sum---exactly concatenate-and-QR (well-posedness needs $r'\le\dim(\sum_i\col\Q_i)$). For smaller $r'$ it keeps the $r'$ highest-energy directions, a \emph{distinct} rule from the ad-hoc cap $\gamma$.
(3) The weights $w_i$ give an explicit per-concept strength knob (default $w_i{=}\|\PP_i\W_0\|_F$; learning it against a perceptual objective is future work), the geometric counterpart of PaRa's hand-tuned rank allocation.

\paragraph{What the optimum does---and does not---guarantee.}
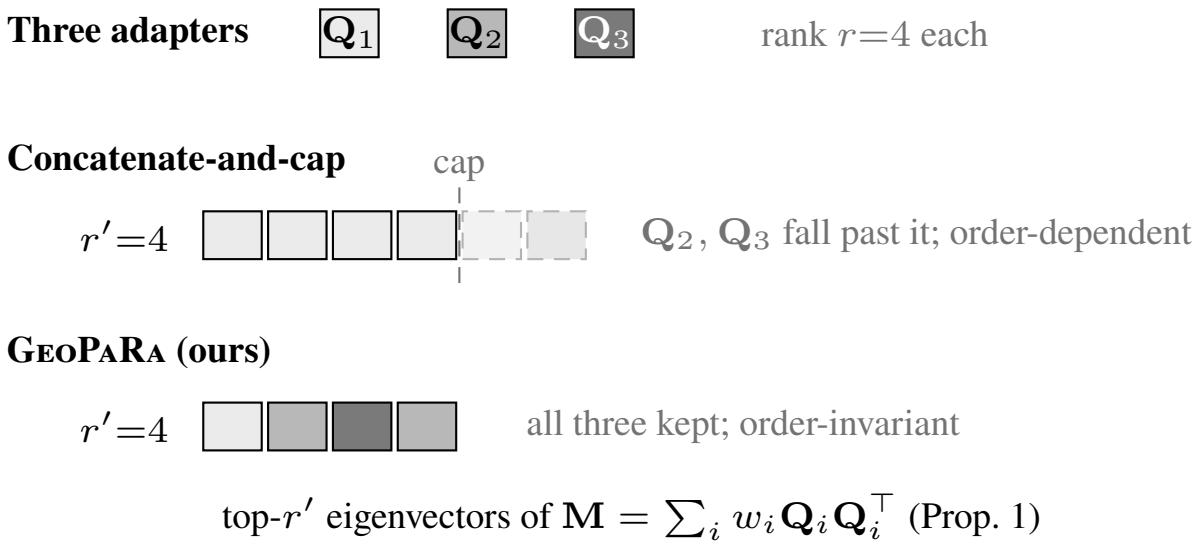
\begin{figure}[t]\centering
\begin{tikzpicture}[
  x=1pt,y=1pt,
  slot/.style={draw,rectangle,minimum width=11pt,minimum height=9pt,inner sep=0pt,font=\scriptsize},
  cA/.style={slot,fill=black!8},
  cB/.style={slot,fill=black!28},
  cC/.style={slot,fill=black!52,text=white},
  gone/.style={slot,draw=black!30,densely dashed,fill=white},
  hed/.style={font=\scriptsize\bfseries,anchor=west},
  lab/.style={font=\scriptsize,anchor=east},
  note/.style={font=\scriptsize,anchor=west,text=black!55},
]
\def\sw{11}\def\gp{1.2}\def\xz{46}
\newcommand{\slotrow}[2]{\foreach \i/\sty in {#2}{\node[\sty] at ({\xz+\i*(\sw+\gp)},#1) {};}}

\node[hed] at (0,66) {Three adapters};
\foreach \i/\sty/\nm in {0/cA/1,1/cB/2,2/cC/3}
  {\node[\sty] at ({68+\i*24},66) {$\Q_{\nm}$};}
\node[note] at (142,66) {rank $r{=}4$ each};

\node[hed] at (0,42) {Concatenate-and-cap};
\node[lab] at ({\xz-\sw/2-3},28) {$r'{=}4$};
\slotrow{28}{0/cA,1/cA,2/cA,3/cA}
\foreach \i/\gh in {4/black!28,5/black!52}
  {\node[gone,fill=\gh,fill opacity=.18,text opacity=1] at ({\xz+\i*(\sw+\gp)},28) {};}
\draw[densely dashed,black!55] ({\xz+3.5*(\sw+\gp)+\sw/2-5.5},{28-9}) -- ++(0,18)
  node[above,font=\scriptsize,text=black!55,inner sep=1pt] {cap};
\node[note] at ({\xz+6*(\sw+\gp)},28) {$\Q_2,\Q_3$ fall past it; order-dependent};

\node[hed] at (0,6) {\sys\ (ours)};
\node[lab] at ({\xz-\sw/2-3},-8) {$r'{=}4$};
\slotrow{-8}{0/cA,1/cB,2/cC,3/cB}
\node[note] at ({\xz+4*(\sw+\gp)+3},-8) {all three kept; order-invariant};
\node[font=\scriptsize,anchor=west] at ({\xz-\sw/2},-25)
  {top-$r'$ eigenvectors of $\M=\sum_i w_i\Q_i\Q_i^{\top}$ (Prop.~1)};
\end{tikzpicture}
\caption{Merging three rank-4 adapters under a budget $r'{=}4$. Concatenate-and-cap spends the budget adapter by adapter, so whatever falls past the cap contributes nothing and the result is order-dependent; \sys\ takes the top-$r'$ eigenvectors of the weighted projector sum. Shading marks the source adapter.}
\label{fig:method}
\end{figure}

Under a rank budget $r'<\sum_i r_i$, $\PP^\star$ keeps the top-$r'$ directions of $\M$, whereas concatenate-and-cap fills the budget concept-by-concept and starves whichever falls past it. \textbf{We do not claim that optimality \emph{causes} balance.} Eq.~\eqref{eq:mergeobj} maximizes total captured energy, which is not the same as equalizing it: with equal weights and exactly orthogonal concept subspaces the top-$r'$ eigenspace of $\M$ is degenerate, and a solution that spends the entire budget on a subset of the concepts---dropping the rest---is \emph{equally} optimal. What the optimum \emph{does} guarantee is unconditional and subspace-level: no rank-$r'$ projector captures more weighted energy, for \emph{any} ordering. That the realized optimum is \emph{also} balanced on our adapters is an \textbf{empirical observation under the tested conditions} (\S\ref{sec:exp}), presented as such throughout. The budget $r'$ and weights control the trade-off: raising $r'$ to $\dim(\sum_i\col\Q_i)$ recovers the lossless union, raising $w_i$ protects concept $i$. Whether the subspace gain reaches \emph{image} metrics is a separate question, answered---and bounded---in \S\ref{sec:exp}.

\section{Theoretical Analysis}\label{sec:theory}
We collect the properties that make C1 sound and C2 exact. Proofs of P1--P3 are short and given here; P4 is Proposition~\ref{prop:merge}.

\paragraph{P1 (Gauge invariance / quotient).}
By Eq.~\eqref{eq:gauge}, $\Loss(\B)=\Loss(\B\mathbf{G})$ for all $\mathbf{G}\in\GL(r)$, so $\Loss$ is well defined on $\Gr(r,d)$. Hence the learning problem is intrinsically a problem on $\Gr(r,d)$, and Grassmann optimization is its faithful realization.

\paragraph{P2 (Redundant dimensions; corrected).}
A full-rank factor $\B$ has a $\GL(r)$ orbit of dimension $r^2$ along which $\Loss$ is constant, so the intrinsic dimension is $\dim\Gr(r,d)=r(d-r)$ and $r^2$ ambient directions are \emph{parameter redundancy}. C1 optimizes exactly the $r(d-r)$ effective directions. \emph{We state this dimensionally because the stronger spectral form is false.} Invariance gives zero \emph{second variation} along orbit tangents, but $\nabla^2\Loss\,\xi=0$ for an orbit tangent $\xi$ requires the mixed tangent--normal block to vanish as well; away from a critical point the first-order term does not vanish and that block generally couples the two, so orbit tangents need not be null eigenvectors. The eigenvalue statement therefore holds \emph{at critical points}, not at every point.

\paragraph{P3 (Hypothesis-class equivalence).}
The ambient parameterization (factor $\B$, then QR) and the Grassmann parameterization (frame $\Q$) realize the \emph{same} set of layers $\{(\Id-\PP)\W_0:\PP \text{ a rank-}r\text{ projector}\}$ and the same global optima. Therefore C1 cannot change attainable solution quality; its gains are confined to optimization geometry (conditioning, stability, sensitivity to initialization / learning rate / weight decay, and seed variance). \emph{We will not claim a quality ceiling for C1}; we test it on the optimization metrics it can affect (Section~\ref{sec:exp}).

\paragraph{P4 (Merge optimality).}
Proposition~\ref{prop:merge}: the global optimum of the weighted projection-distance merge is the closed-form top-$r'$ eigenprojection of $\M$. Unlike iterative Grassmann-mean methods~\citep{huper2013averaging,marrinan2014finding}, it is exact and in closed form for this metric and rank constraint.

\paragraph{P5 (Coincidence with PaRa at the no-truncation boundary).}
For \emph{any} positive weights and $r'{=}\dim(\sum_i\col\Q_i)$ (which equals $\sum_i r_i$ under general position), the optimal merge projects onto $\sum_i\col\Q_i$---PaRa's concatenate-and-QR result; for smaller $r'$ it keeps the highest-energy directions. The two rules therefore \emph{coincide} at the no-truncation boundary, and under a budget the energy-optimal truncation is a \emph{distinct} rule, neither a special case nor a strict superset of the $\gamma$-cap. We say ``coincides,'' not ``strictly generalizes,'' because the latter would also have to subsume the cap's behaviour under truncation, which it does not. The concatenate-and-cap rule itself is our operationalisation of PaRa's per-layer cap parameter.

\section{Experiments}\label{sec:exp}
\subsection{Setup}
We evaluate on Stable Diffusion~1.5~\citep{rombach2022highresolution,ho2020denoising} with eight DreamBooth~\citep{ruiz2023dreambooth} concepts---six objects (\texttt{dog, sunglasses, backpack, teapot, candle, rc\_car}) and two styles (\texttt{watercolor, sketch})---rendered with a deterministic DPM++ sampler in the DDIM family~\citep{song2021ddim} and \emph{independent} per-concept initialization. We report \textbf{CLIP-I}, \textbf{DINO-I} (object \emph{identity}), \textbf{CLIP-T}, and, at the subspace level, the per-concept \emph{captured energy} $\|\Q^{\star\top}\Q_i\|_F^2/r_i\in[0,1]$. Reductive PaRa adapters personalize all eight concepts at fidelity comparable to additive adapters (\texttt{dog} $0.906/0.841$; App.~A, K2). Trained independently the concept subspaces are \emph{near-orthogonal}: mean pairwise overlap $0.014$, essentially the random floor $r/d$ (App.~B, T)---an earlier shared-initialization run had wrongly suggested ${\sim}0.9$, which we correct. \textbf{Pre-specification and resampling unit.} A protocol written \emph{before} the baseline runs fixed \textbf{worst-concept DINO-I} and \textbf{all-present} as the primary criteria, so neither was chosen post hoc; the per-concept breakdown of Table~\ref{tab:order} was \emph{not} pre-registered and is descriptive. Every bootstrap interval below uses a two-level unit fixed in advance (App.~DD): \emph{seeds} within a combination, then \emph{combinations} for the aggregate. \textbf{For space, only load-bearing results appear here; the full battery---rank / data / sampler / layer ablations (App.~K, Y, S, J), the complete merge sweeps, and all 18 figures---is in the Technical Appendix, cited inline as ``App.~X''.}

\subsection{What the exact optimum guarantees (a by-construction subspace gap)}
Under any compressive budget $r'<\sum_i r_i$, concatenate-and-QR truncates an orthonormalized stack and \emph{provably} drops whichever concepts fall past the cut---for \emph{every} ordering, including the oracle best-of-all (App.~X)---whereas \textsc{GeoMerge} returns the global optimum, which on these adapters also retains every concept (an \emph{empirical} property of the realized solution, not a consequence of optimality; \S\ref{sec:merge}). The closed form is numerically exact (72 configs, matching Prop.~\ref{prop:merge} to $7\times10^{-3}$ absolute---max relative error $2.7\times10^{-5}$ over objectives $6.59$--$289.49$---and $16\%$ lower objective than concat-and-QR; App.~H), order-invariant, and extends to style$\,\oplus\,$content (App.~P). On real adapters the worst-concept captured-energy gap is accordingly large ($\Delta\,{+}0.53$ to $+0.70$ over $k{=}2$--$8$; App.~C). \emph{Captured energy is \textsc{GeoMerge}'s own objective, so this gap is partly by construction}; the load-bearing tests are a metric it does \emph{not} optimize and baselines that are not merely hard truncation---both next.

\subsection{The advantage holds on identity---a metric we do not optimize}
Captured energy is what \textsc{GeoMerge} optimizes, so the decisive test is a metric it does \emph{not}: DINO-I (rendered object identity). The effect is a \emph{redistribution}, and we report all three statistics so the trade is visible: averaged over the four concepts of Table~\ref{tab:order}, \textsc{GeoMerge} raises the \emph{worst} concept by $\mathbf{+0.152}$ (\texttt{backpack} $0.364\!\to\!0.516$), lowers the \emph{best} by $-0.164$ (\texttt{dog} $0.831\!\to\!0.645$), and leaves the \emph{mean} essentially unchanged ($0.604\!\to\!0.592$, $-0.012$; 4 render seeds, std $\le0.05$; App.~Q), with the same worst-case pattern on CLIP-I (App.~L). Worst-case is the right criterion here: one merged adapter must serve \emph{every} concept and is only as good as the one it drops; the extended version shows a qualitative panel.

\paragraph{The advantage is not just ``avoid truncation'' (the decisive test).}
$\gamma$-cap is \emph{hard} truncation, so any balanced heuristic would close
that gap. We therefore compare against two \emph{tuned} balanced same-family
baselines (same $\Q_i$, $r'{=}4$ for \emph{all} methods, 12 combinations
$\times$ 12 seeds): proportional allocation and a round-robin greedy that
refills the currently-starved concept. These \emph{do} neutralise
$\gamma$-cap's starvation (worst-concept captured energy $0.007$ / $0.212$ /
$0.217$ / $0.254$ for $\gamma$-cap / proportional / round-robin /
\textsc{GeoMerge}), yet the identity gap survives: \textsc{GeoMerge} beats the
\emph{best} of them on worst-concept DINO-I by $\mathbf{+0.043}$ ($95\%$ CI
$[+0.029,+0.056]$, $11/12$), while the all-present difference ($+0.035$) crosses
zero ($5/12$, n.s.; counterexample \texttt{dog+teapot+candle}; App.~FF).
Absolute means over the 12 combinations, so the deltas read against a scale:
worst-concept DINO-I $0.327$ / $0.357$ / $0.369$ / $\mathbf{0.413}$; all-present
$0.604$ / $0.695$ / $0.688$ / $\mathbf{0.778}$. The ``best balanced baseline''
is the \emph{per-combination} maximum of the two heuristics scored on those same
combinations rather than held out---a rule that favours the baselines, not us
(App.~FF). The residual $+0.043$ is a worst-case identity gain remaining
\emph{after} balancing is accounted for; we no longer read it as evidence that
optimality produces balance. The weights $w_i$ also give continuous per-concept
strength control (App.~F, R), a knob $\gamma$-cap lacks.

\begin{table}[t]\centering\small
\begin{tabular}{@{}lrr@{}}
\toprule
concept (concat order) & \textsc{GeoMerge} & $\gamma$-cap \\
\midrule
dog (1st) & $0.645\pm0.040$ & $0.831\pm0.009$ \\
sunglasses (2nd) & $0.667\pm0.008$ & $0.726\pm0.044$ \\
backpack (3rd) & $0.516\pm0.017$ & $0.364\pm0.050$ \\
teapot (4th) & $0.540\pm0.036$ & $0.493\pm0.019$ \\
\textbf{worst (min)} & \textbf{0.516} & 0.364 \\
\bottomrule
\end{tabular}
\caption{Per-concept DINO-I with error bars ($k{=}4$, $r'{=}16$, 4 seeds). $\gamma$-cap starves the late \texttt{backpack}; \sys\ keeps every concept above it.}
\label{tab:order}

\end{table}

\paragraph{Does the subspace do more than stay inside the union?}
Three controls test this. A random $r'$-subspace of $\mathrm{span}\{\Q_i\}$
(same protocol) reaches worst-concept captured energy $0.183$ and DINO-I
$0.361$, against \textsc{GeoMerge}'s $0.254$ and $0.413$: staying inside the union is
not sufficient, though on DINO-I it already matches the tuned baselines above
($0.357$, $0.369$). An explicit \emph{max-min} allocation
reaches $0.408$---a tie at this resolution, so the gain is not specific to the
total-energy objective. Weights matter little: uniform weights cost $0.006$ and $\pm10\%$
perturbations move it between $-0.009$ and $+0.003$ (realised
$w_i\in[0.21,0.29]$ at $k{=}4$, median relative eigengap $0.018$).

\paragraph{How broadly the composition advantage holds (a measured, honest bound).}
We pre-registered a strict criterion---win worst-case all-present on
$>\!60\%$ of combinations \emph{and} aggregate $95\%$ CI excluding $0$---and ran
$24$ compositions $\times\,24$ seeds at a tight budget (App.~DD). The aggregate
effect is significant on both metrics (all-present $\Delta\,{+}0.082$, CI
$[+0.016,+0.148]$; worst-concept CLIP-I $\Delta\,{+}0.021$, CI
$[+0.009,+0.034]$), but \textsc{GeoMerge} wins only $14/24\,({=}58\%)$ of
combinations---short of the $60\%$ bar, which we did not relax. So this is a
\emph{small but significant aggregate advantage present in a bare majority of
compositions}, not a clear-majority win. The 24 per-combination intervals are
\emph{uncorrected}; at $\alpha{=}0.05$ Holm retains
\texttt{sunglasses+watercolor} ($\Delta{+}0.500$) and
\texttt{dog+sunglasses+teapot} ($\Delta{+}0.375$), and Benjamini--Hochberg
retains those two \emph{and the negative} \texttt{dog+candle}
($\Delta{-}0.292$)---the counterexample survives FDR correction, so it is as
robust as the wins. The aggregate interval is a single pre-specified test and is
unaffected. On a wider pool (CustomConcept101, 40 combinations $\times$ 24
seeds) the all-present improvement is $\Delta\,{+}0.061$ (CI $[+0.014,+0.108]$)
with \textsc{GeoMerge} ahead on $26/40\,({=}65\%)$; this extends the effect
beyond the original eight concepts but does not retrospectively meet the bar
pre-registered for that pool.

\paragraph{Multi-concept composition.} Under starvation pressure---content+style, high $k$, tight budgets---the merged adapter keeps concepts in frame that hard truncation drops (all-present: content+style $+0.12$, $k{=}4$ $+0.21$); on \texttt{dog+sunglasses+teapot} a 24-seed paired bootstrap gives $+0.38$ (CI $[+0.17,+0.58]$); a 12-seed qualitative panel is in the extended version. All-present is itself a worst-case criterion, so it corroborates the identity result; as the breadth study shows, it is concept-dependent---large where truncation starves a concept, floored to parity where the base model renders both anyway (App.~AA).

\paragraph{Where the gain lives: budget and concept count.} The image-level gain
\emph{requires} a compressive budget---at $r'=\sum_i r_i$ the rule coincides
with concat+QR (P5) and the difference is exactly zero---but it is \emph{not}
largest at the tightest budget: over the six matched $(k,r')$ pairs of
App.~D/D$'$ the looser budget wins three and the tighter three, with $k{=}4$
favouring the looser at both ranks ($+0.087\!\to\!+0.118$ at rank 8;
$+0.082\!\to\!+0.163$ at rank 16) and $k{=}8$ the tighter. Captured energy, by
contrast, rises monotonically with the budget ($0.315$ at $r'{=}8$ to $0.912$ at
$r'{=}28$, $k{=}4$; App.~O). Across $k$: in the objects-only rank-16 test the
worst-concept DINO-I advantage is $+0.045$ at $k{=}4$ and \emph{reverses} to
$-0.047$ at $k{=}6$ (App.~Z), and the half-budget sweep over $k{=}2/3/4/6$
($+0.042/{+}0.083/{+}0.012/{+}0.018$; App.~W) is not monotone either.
\textbf{Real at low $k$, not robust at higher $k$.}

\paragraph{Is the budget needed at all?}
We compare unconstrained concatenation ($r'=\sum_i r_i$) against budgeted
\textsc{GeoMerge} at $k{=}2,3,4$ on both backbones. At $k{=}2$ unconstrained
concatenation is slightly ahead on worst-concept DINO-I ($0.581$ vs.\ $0.574$ on
SD1.5; $0.691$ vs.\ $0.683$ on SDXL); at $k{=}4$ budgeted \textsc{GeoMerge} is
ahead on worst-concept DINO-I ($0.402$ vs.\ $0.371$; $0.466$ vs.\ $0.438$) and
all-present ($0.604$ vs.\ $0.563$; $0.750$ vs.\ $0.708$) at a quarter of the
concatenation rank; CLIP-I follows. This does not
establish that a budget is necessary, and we keep the contribution scoped to the
rank-budgeted regime. What a cap limits is real either way: an \emph{uncapped}
merge removes up to $\sum_i r_i$ directions per layer from $\W_0$---at $k{=}8$,
$r{=}8$ that is $64$ of the $d{=}320$ row space, a fifth---and the per-layer cap
is PaRa's own design parameter, not ours. Our rank ablation (App.~K2) shows no loss \emph{on objects}
from rank 4 to 16 (\texttt{dog} DINO-I $0.825\!\to\!0.847$),
but a decline on both styles
(\texttt{watercolor} $0.430\!\to\!0.385$,
\texttt{sketch} $0.230\!\to\!0.212$).
However, this ablation varies the rank of a single adapter,
rather than the subspace removed by merging, and therefore
does not independently establish the necessity of a rank cap.

\subsection{The advantage reproduces on a second backbone (SDXL)}
A reviewer's first request is whether the effect is SD1.5-specific. It is not. We ported the dimension-agnostic reductive adapter to SDXL~1.0 (the original PaRa backbone: dual text encoders, \texttt{add\_time\_ids}) and retrained the six concepts. Single-concept fidelity matches SD1.5 almost exactly (dog CLIP-I/DINO-I $0.923/0.833$ at rank 16; grid in App.~BB), so the adapter personalizes equally well. The merge advantage carries over with the \emph{same sign and comparable magnitude}: worst-concept captured energy $\Delta\,{+}0.54$ to $+0.56$ (vs.\ $\gamma$-cap's near-zero), and the out-of-objective worst-concept DINO-I advantage is positive at every $k$ and---mirroring the SD1.5 rank-dependence---\emph{grows with rank} ($+0.099$, $+0.079$, $+0.111$ at $k{=}2,3,4$ and rank 16; App.~BB); the $k{=}3$ all-present advantage also reproduces ($1.00$ vs.\ $0.875$). The effect is not backbone-specific.

\subsection{Against the additive-family merges (comparable on these four pairs)}

Should a practitioner use restriction-adapter merging at
all, or the more widely adopted additive merging methods?
We answer this question end-to-end on SDXL---same backbone,
data, DreamBooth prompts, and 8 seeds---against naive LoRA
summation, Orthogonal Adaptation~\citep{po2024orthogonal},
and ZipLoRA~\citep{shah2024ziplora}
(Table~\ref{tab:crossmethod}).
\textbf{Every method uses its own native adapter},
trained independently on the same backbone, data, prompts,
and \texttt{to\_q/k/v/out.0} Linears---none is derived
from PaRa, Orthogonal Adaptation retains its orthogonality
constraint, and ZipLoRA adds a 250-step merger (App.~CC).
Naive LoRA summation, Orthogonal Adaptation and ZipLoRA each use $23.4$M
trainable parameters per concept against \sys's $11.7$M, all trained for $500$
optimiser steps per concept; ZipLoRA additionally fits a $250$-step merger. Each method therefore runs under its native
parameterisation at a matched training-step budget.

\textbf{Cross-method comparison.}
On these four pairs, \sys\ achieves \emph{comparable}
performance to the evaluated additive merging methods.
The results do not establish greater robustness:
Orthogonal Adaptation and ZipLoRA also retain both
concepts in every evaluated case, and the only observed
dropout occurs with naive summation on
\texttt{dog+sunglasses}.
Unlike ZipLoRA, \sys\ requires no per-pair merger
optimisation, although this property is shared by
Orthogonal Adaptation.
On worst-concept fidelity, \sys\ ties or wins in
approximately half of the comparisons, with two
counterexamples; on content$+$style compositions,
no method consistently dominates.
\textbf{Scale.}
Against the \emph{same-protocol} single-concept reference
(SDXL rank-8 DINO-I:
\texttt{dog} $0.849$,
\texttt{teapot} $0.575$,
\texttt{backpack} $0.561$; App.~BB),
the merged worst-concept DINO-I values
($0.117$--$0.254$) are substantially lower.
This indicates considerable identity degradation
under two-concept merging across all four methods.
\textbf{Missing measurements.}
ZipLoRA's worst-concept DINO-I is unavailable because
the original evaluation recorded only content-side
DINO-I ($0.761$, $0.508$).
Since style-side DINO-I was not computed,
the worst-concept minimum cannot be determined.
\textbf{Uncertainty.} Eight-seed $95\%$ interval half-widths run
$0.014$--$0.037$ for CLIP-I and $0.016$--$0.041$ for worst-concept DINO-I
(extended version). Every sub-$0.01$ gap in the table has a paired interval
containing zero, so none is evidence of superiority at this scale. The
load-bearing claims remain the provable optimality \emph{within} the restriction
family and the cross-backbone reproduction.

\begin{table}[t]\centering\footnotesize
\setlength{\tabcolsep}{3.5pt}
\begin{tabular}{@{}llrrr@{}}
\toprule
task & method & w.CLIP-I & w.DINO-I & all-pres. \\
\midrule
\multirow{3}{*}{\shortstack[l]{\texttt{dog+}\\\texttt{sunglasses}}}
 & \textbf{\sys} & \textbf{0.665} & \textbf{0.219} & \textbf{1.00} \\
 & naive-sum & 0.579 & 0.117 & 0.00 \\
 & OrthAdapt & 0.646 & 0.173 & 1.00 \\
\midrule
\multirow{3}{*}{\shortstack[l]{\texttt{dog+}\\\texttt{backpack}}}
 & \sys & \textbf{0.731} & \underline{0.209} & 1.00 \\
 & naive-sum & 0.650 & \textbf{0.254} & 1.00 \\
 & OrthAdapt & 0.724 & 0.199 & 1.00 \\
\midrule
\multirow{4}{*}{\shortstack[l]{\texttt{dog+}\\\texttt{watercolor}}}
 & \textbf{\sys} & \textbf{0.651} & \textbf{0.189} & 1.00 \\
 & naive-sum & 0.647 & 0.166 & 1.00 \\
 & OrthAdapt & \textbf{0.651} & 0.185 & 1.00 \\
 & ZipLoRA & 0.621 & --- & 1.00 \\
\midrule
\multirow{4}{*}{\shortstack[l]{\texttt{teapot+}\\\texttt{sketch}}}
 & \sys & \underline{0.672} & 0.190 & 1.00 \\
 & naive-sum & \textbf{0.715} & \textbf{0.195} & 1.00 \\
 & OrthAdapt & 0.707 & 0.167 & 1.00 \\
 & ZipLoRA & 0.714 & --- & 1.00 \\
\bottomrule
\end{tabular}
\caption{Multi-concept comparison on SDXL against the additive family (8 seeds; worst $=$ min over the two concepts). \textbf{Comparable on these four pairs, not more robust.} \textbf{Bold} $=$ best per block; \underline{underlined} $=$ a \sys\ loss. Protocol: App.~CC.}
\label{tab:crossmethod}

\end{table}

\subsection{Robustness, capabilities, and a null result on C1}
\textbf{The conclusion does not hinge on the objective.} Replacing the bare projector distance with a reachable-weight objective $\sum_i w_i\|(\PP_i-\PP)\W_0\|_F^2$ (closed form again by Ky Fan, with $\M{=}\Id$ recovering \textsc{GeoMerge}; App.~GG) selects a genuinely different subspace---mean principal angle $42.6^\circ$---yet yields no measurable image-metric difference (worst-concept DINO-I $\Delta\,{-}0.006$, CI $[-0.023,+0.010]$), so we keep the simpler form. \textbf{Capabilities.} The merge preserves editability (CLIP-T unchanged through a 4-way merge; App.~M), is sampler-robust (CLIP-I spread $0.007$ over nine settings; App.~S), data-efficient (App.~Y), and costs milliseconds ($\le2\times\,\gamma$-cap; App.~N).

\paragraph{The Stiefel training geometry: a guarantee with no measurable payoff.}
Under its best chance to matter---an SDXL stress sweep over rank $\{16,32\}\times$ learning rate $\{2{\times}10^{-4},10^{-3}\}$---the conditioning claim is real and scales with stress (ambient $\mathrm{cond}(\B)$ drifts to $1.67$ at rank 16 and $1.90$ at rank 32, learning rate $10^{-3}$; the Stiefel frame stays $1.00$), but it buys nothing measurable: in \emph{every} regime ambient PaRa reaches equal-or-lower final loss, converges equal-or-faster, has identical seed variance, and never diverges ($\mathrm{cond}\approx1.9$ is still well conditioned; App.~EE). We report C1 as a cost-free parameterization, \emph{not} a source of gain, and rest the contribution on the merge.

\section{Discussion and Limitations}\label{sec:limits}
\textbf{Scope \& metric.} \sys's guarantees hold at the \emph{subspace} level; they reach pixels clearest as a worst-case identity gain at low concept counts, but the generative floor masks the subspace gain elsewhere (App.~D, Z, AA). \textbf{We withdraw the causal claim} that optimality \emph{produces} balance: the objective maximizes total captured energy, and with equal weights and orthogonal subspaces a concept-dropping solution is equally optimal (\S\ref{sec:merge}). \emph{What is withdrawn is the explanation, not the measurements}---the subspace-level optimum is untouched, and so is the $+0.043$ worst-concept DINO-I over tuned balanced baselines (11/12). Prop.~\ref{prop:merge} is exact only for the projection (chordal) metric; learning $w_i$ perceptually is future work. \textbf{Breadth.} The advantage holds on a bare majority ($58\%$) of combinations and floors to parity where the base model renders both concepts unaided; eight concepts is a narrow pool. \textbf{Cross-family.} \sys\ is \emph{comparable} on the four pairs tested; that table does not establish greater robustness, only that the single observed dropout was naive summation's. \textbf{Training geometry.} By P3 and App.~EE the Stiefel form changes neither attainable quality nor optimization.

\paragraph{When the merge helps.} The merge can only help under a \emph{compressive} budget: at $r'=\sum_i r_i$ it coincides with concat+QR (P5) and the difference is zero by construction. Within the compressive regime the gain is \emph{not} monotone in tightness---of the six matched budget pairs in App.~D/D$'$, three favour the looser budget and three the tighter, and at $k{=}4$ the looser budget wins at both ranks---nor monotone in $k$ (App.~W). The defensible envelope is therefore: \emph{real at low concept counts, not robust at higher ones}, reversing at $k{=}6$ at rank 16 (App.~Z).

\section{Conclusion}\label{sec:conclusion}
Restriction adapters are Grassmannian objects, yet their composition has been heuristic concatenation. We treat \emph{merging} principledly, in the rank-budgeted regime: a closed-form, provably optimal merge that coincides with concatenate-and-QR at no truncation and replaces the heuristic cap under a budget. Its image-level gain is a redistribution toward the worst concept, modest in breadth.

\setlength{\emergencystretch}{2em}
\bibliography{geopara}

\makeatletter
\@ifundefined{EXTENDED}{}{%
  \appendix
\newcommand{\gm}{\textsc{GeoMerge}\xspace}
\graphicspath{{appendix/figures/}{appendix/samples/}}
\setcounter{secnumdepth}{0}   

\section*{Technical Appendix}

\noindent\textbf{About this appendix.} This is the supplementary \emph{Technical Appendix} for the main paper. All numbers are \textbf{measured} on Stable Diffusion~1.5 (or SDXL~1.0 where stated, in App.~BB, CC, EE) with DreamBooth concepts in an isolated environment; none are fabricated, counterexamples and null results are reported as such, and each is traceable to a \texttt{results/*.json} file (cited per section). The eight concepts are \texttt{dog, sunglasses, backpack, teapot, candle, rc\_car} (objects) and \texttt{watercolor, sketch} (styles). Metrics: CLIP-I (image similarity), DINO-I (object identity), CLIP-T (text alignment), and captured energy $\|\mathbf{Q}^{\star\top}\mathbf{Q}_i\|_F^2/r_i$. Merge methods share the \textbf{same trained $\mathbf{Q}_i$} (a restriction-family comparison). \textbf{Section letters (A--Z, D$'$, K2) are stable and match the inline ``App.~X'' references in the main paper}: every result here backs a claim made in the main experiments, deferred for space.

\begin{table}[t]\centering\small
\caption{Results at a glance (section letters match main-paper references).}
\label{app:glance}
\setlength{\tabcolsep}{2pt}
\begin{tabular}{@{}p{0.45\columnwidth}p{0.33\columnwidth}c@{}}
\toprule
Claim & Headline number & Where \\
\midrule
\gm{} is the provably optimal multi-concept merge & 100\% win over 66 compressive configs; closed form exact to $7\times10^{-3}$ & H \\
Reductive subspaces are near-orthogonal (independent init) & overlap 0.014 (vs 0.93 shared-init artifact) & B, T \\
Optimal merge dominates in subspace terms & worst-concept captured energy $\Delta\,{+}0.53\ldots{+}0.70$ & C, E, O \\
\ldots but the generative floor mutes it in CLIP-I & $\Delta$CLIP-I$_{\min}$ only $+0.0$--$0.07$ & D, V \\
Image win is worst-case identity, at low $k$ & $\Delta$DINO-I$_{\min}\,{+}0.05$--$0.08$ ($k{\le}4$); reverses at $k{=}6$ & D$'$, Q, Z \\
$\gamma$-cap is order-biased; \gm{} is order-invariant & $\gamma$-cap starves the late concept & E, L, Q, V \\
\gm{}-only: continuous weighted control & monotonic per-concept strength & F, R \\
No practical costs & merge $\le2\times\gamma$-cap (ms); editability/sampler unaffected & N, M, S \\
Honest negative: no joint-composition / average-metric SOTA & composition $\Delta{\approx}0$; CLIP-T $\Delta{\approx}0$ & G, M \\
\bottomrule
\end{tabular}
\end{table}

\section{A. Single-concept personalization fidelity}
Rank 8, 3 seeds, HQ DPM++ sampler (Table~\ref{app:A}). Reductive PaRa adapters personalize all eight concepts (objects DINO-I 0.57--0.84; styles lower, as expected for an identity metric). Qualitative grid: \texttt{samples/gallery\_single\_concept.jpg}.

\begin{table}[t]\centering\small
\caption{Single-concept fidelity (rank 8, 3 seeds).}
\label{app:A}
\begin{tabular}{@{}lrrr@{}}
\toprule
concept & CLIP-I & DINO-I & CLIP-T \\
\midrule
dog & 0.906 & 0.841 & 0.275 \\
sunglasses & 0.878 & 0.710 & 0.288 \\
backpack & 0.911 & 0.589 & 0.303 \\
teapot & 0.862 & 0.568 & 0.285 \\
candle & 0.844 & 0.619 & 0.279 \\
rc\_car & 0.831 & 0.626 & 0.305 \\
watercolor (style) & 0.800 & 0.371 & 0.231 \\
sketch (style) & 0.749 & 0.343 & 0.250 \\
\bottomrule
\end{tabular}
\end{table}

\begin{figure}[t]\centering
\includegraphics[width=0.95\columnwidth]{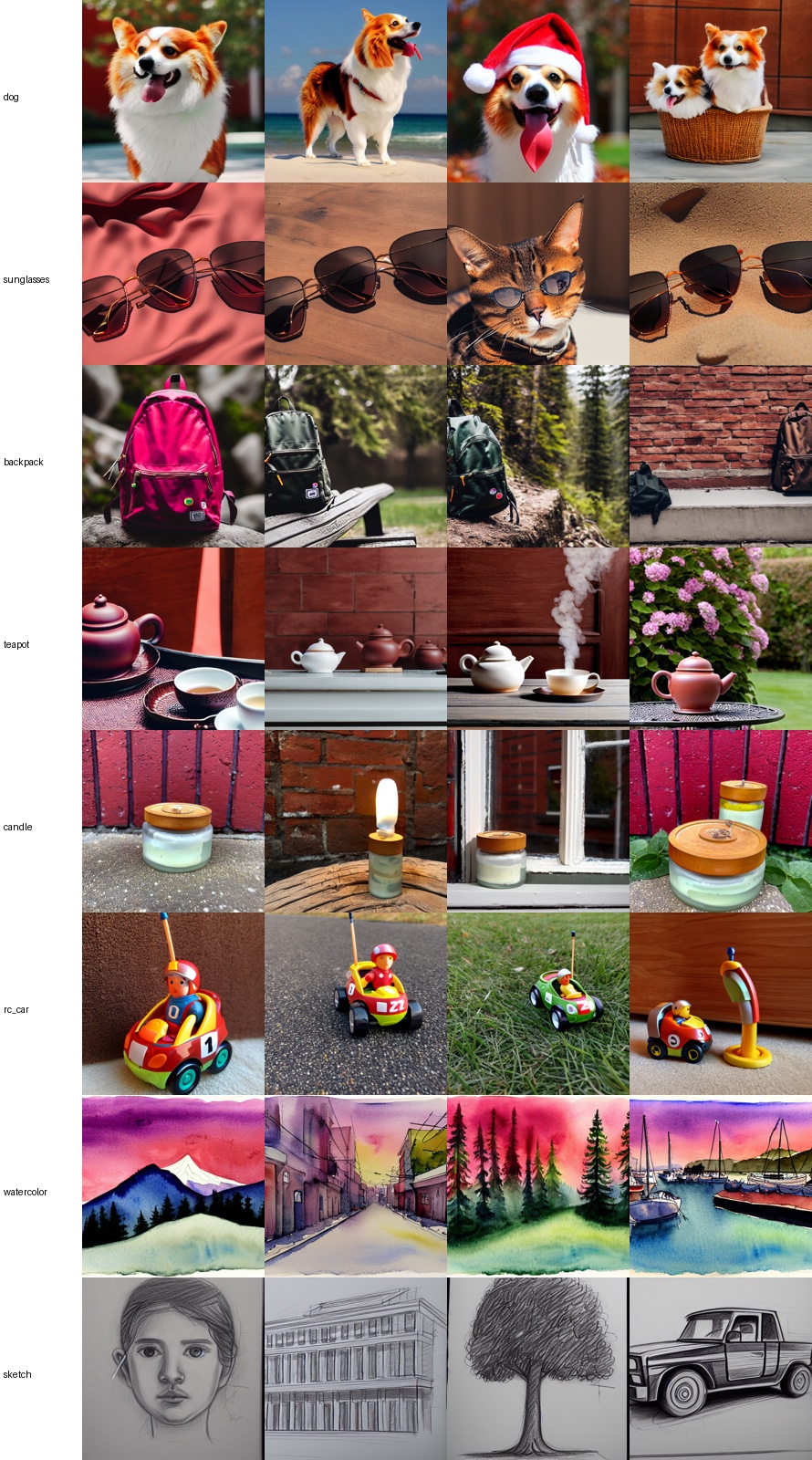}
\caption{Eight concepts $\times$ contexts personalization grid (A).}
\label{app:figA}
\end{figure}

\section{B. The init-seed artifact (a methodological finding)}
Reductive subspaces are \emph{not} intrinsically overlapping: the $\sim$0.9 overlap seen with a shared initialization seed is entirely a shared-init artifact. Independent per-concept initialization yields near-orthogonal subspaces (random $r$-dim subspaces overlap $\approx r/d$). See Table~\ref{app:B} and Fig.~\ref{app:figB}; full pairwise matrix in T (\texttt{ablation\_init\_overlap.json}).

\begin{table}[t]\centering\small
\caption{Mean pairwise subspace overlap, 8 concepts, rank 8, 28 pairs (B).}
\label{app:B}
\begin{tabular}{@{}lr@{}}
\toprule
init scheme & mean pairwise overlap \\
\midrule
shared seed (all concepts seed 0) & 0.931 \\
independent seeds (distinct per concept) & 0.014 \\
\bottomrule
\end{tabular}
\end{table}

\begin{figure}[t]\centering
\includegraphics[width=0.9\columnwidth]{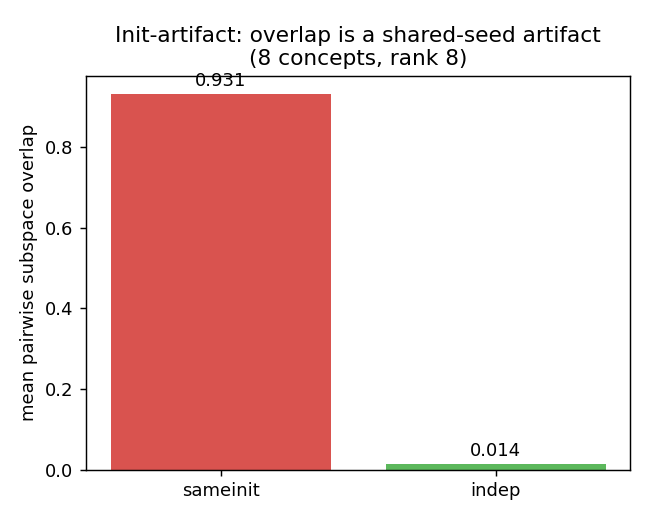}
\caption{Subspace overlap: shared-seed 0.93 vs independent 0.01 (B).}
\label{app:figB}
\end{figure}

\section{C. Optimal-merge captured-energy advantage on separated concepts}
\gm{} $\mathbf{P}^\star{=}\text{top-}r'(\sum_i w_i\mathbf{Q}_i\mathbf{Q}_i^\top)$ vs $\gamma$-cap (concat+QR+truncate), independent-init concepts, rank budget $r'<\sum_i r_i$. Min per-concept captured energy (Table~\ref{app:C}). When concepts are separated and compressed, $\gamma$-cap \emph{drops} concepts past $r'$ (captured $\to$ 0.01--0.06) while \gm{} \emph{balances} (0.55--0.73); the advantage is dramatic in subspace terms ($\Delta$ up to $+0.70$) and holds across $k$. (\texttt{benchmark\_indep.json}.)

\begin{table}[t]\centering\small
\caption{Min per-concept captured energy, \gm{} vs $\gamma$-cap (C).}
\label{app:C}
\begin{tabular}{@{}rrrrrr@{}}
\toprule
$k$ & $\sum r_i$ & $r'$ & \gm{} & $\gamma$-cap & $\Delta$ \\
\midrule
2 & 16 & 8 & 0.549 & 0.015 & $+0.534$ \\
3 & 24 & 16 & 0.728 & 0.029 & $+0.699$ \\
4 & 32 & 16 & 0.582 & 0.029 & $+0.554$ \\
6 & 48 & 24 & 0.608 & 0.043 & $+0.565$ \\
8 & 64 & 32 & 0.626 & 0.057 & $+0.569$ \\
any & $\Sigma$ & $\Sigma$ (full) & 1.000 & 1.000 & $+0.000$ (P5) \\
\bottomrule
\end{tabular}
\end{table}

\begin{figure}[t]\centering
\includegraphics[width=0.9\columnwidth]{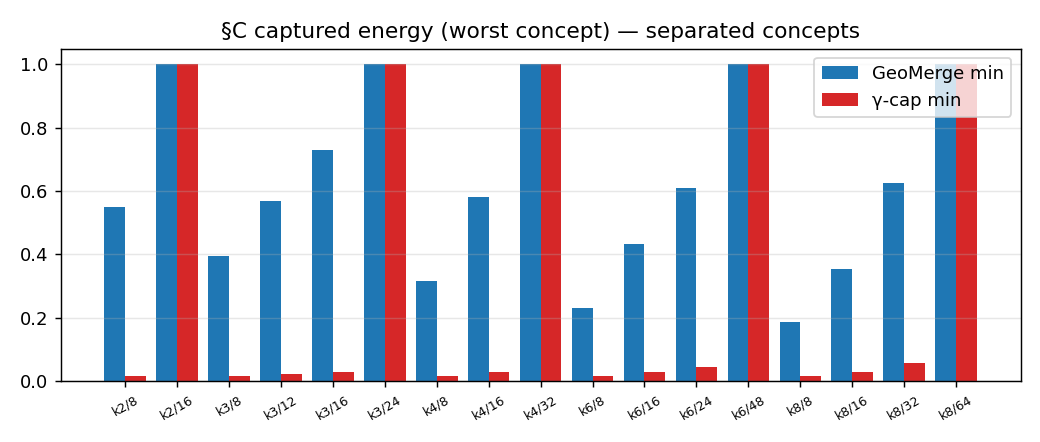}
\caption{Captured energy (worst concept): \gm{} vs $\gamma$-cap on the separated set (C).}
\label{app:figC}
\end{figure}

\section{D. The generative floor --- why the subspace win is muted in image metrics}
Merge image metrics ($\gm{}-\gamma$-cap), independent-init, rank 8 (Table~\ref{app:D}). \textbf{Key honest finding:} the large captured-energy advantage (C) does \emph{not} fully transfer to image metrics. A concept whose subspace $\gamma$-cap drops to $\sim$0 still renders a \emph{generic} version (frozen base model + prompt produce e.g.\ a generic dog) --- a CLIP-I/DINO-I floor $\sim$0.6--0.7. \gm{}'s edge is therefore clearest where identity matters most (DINO-I, low $k$) and washes out at high $k$. The optimal merge provably preserves more concept subspace; the generative floor caps the image-metric payoff. This is the central nuance of the paper. (\texttt{benchmark\_indep\_r8.json}.)

\begin{table}[t]\centering\small
\caption{Merge image-metric deltas ($\gm{}-\gamma$-cap), rank 8 (D).}
\label{app:D}
\begin{tabular}{@{}rrrr@{}}
\toprule
$k$ & $r'$ & $\Delta$CLIP-I$_{\min}$ & $\Delta$DINO-I$_{\min}$ \\
\midrule
4 & 16 & $+0.039$ & $+0.087$ \\
4 & 24 & $+0.023$ & $+0.118$ \\
6 & 16 & $+0.017$ & $-0.034$ \\
6 & 24 & $-0.001$ & $+0.002$ \\
8 & 16 & $-0.019$ & $-0.010$ \\
8 & 24 & $-0.029$ & $-0.028$ \\
\bottomrule
\end{tabular}
\end{table}

\section{D$'$. Higher rank widens the image-metric advantage (rank 16)}
Same merge benchmark at reductive rank 16 (independent-init), worst-case (min-over-concepts) image metric (Table~\ref{app:Dp}). Mean $\Delta$DINO-I$_{\min}={+}0.099$ over 9 configs, positive in 8/9 --- \textbf{but see the caveat in Z}: this benchmark's $k{=}6$/$k{=}8$ subsets include the two style concepts, whose DINO-I (an object-identity metric) is low and noisy and often becomes the ``worst concept'', inflating $\Delta$. A clean objects-only re-test with error bars (Z) confirms the advantage \emph{only at $k{=}4$} and finds it \emph{reverses at $k{=}6$}. Honest conservative reading: the rank-16 worst-case DINO-I advantage is real at low $k$ ($k{\le}4$, $+0.05$--$0.08$) and not robust at higher $k$. (\texttt{benchmark\_indep\_r16.json}; tempered by \texttt{merge\_seedvar\_r16.json}.)

\begin{table}[t]\centering\small
\caption{Rank-16 worst-case merge metrics (D$'$); see Z for the corrected, conservative reading.}
\label{app:Dp}
\begin{tabular}{@{}rrrrrr@{}}
\toprule
$k$ & $r'$ & $\Delta$CLIP$_{\min}$ & $\Delta$DINO$_{\min}$ & \gm{} & $\gamma$-cap \\
\midrule
4 & 24 & $+0.068$ & $+0.082$ & 0.290 & 0.208 \\
4 & 48 & $+0.028$ & $+0.163$ & 0.331 & 0.168 \\
6 & 24 & $+0.010$ & $+0.164$ & 0.268 & 0.104 \\
6 & 48 & $+0.013$ & $+0.148$ & 0.284 & 0.136 \\
8 & 24 & $+0.030$ & $+0.113$ & 0.217 & 0.104 \\
8 & 48 & $+0.008$ & $+0.054$ & 0.191 & 0.137 \\
\bottomrule
\end{tabular}
\end{table}

\begin{figure}[t]\centering
\includegraphics[width=0.9\columnwidth]{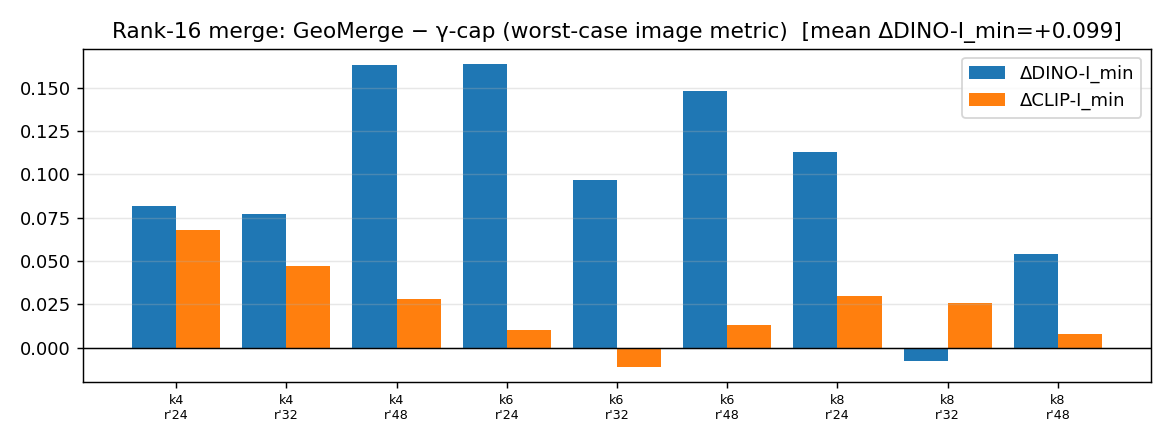}
\caption{Rank-16 merge worst-case $\Delta$DINO-I/$\Delta$CLIP-I bars (D$'$).}
\label{app:figDp}
\end{figure}

\section{E. $\gamma$-cap always starves a concept; \gm{} balances (order-robust)}
Min per-concept captured energy across concat orderings, independent-init (Table~\ref{app:E}). Under a rank budget, $\gamma$-cap keeps the first $r'$ columns' span and drops concepts beyond it (min captured $\approx$ 0.02--0.10) --- \emph{whichever} concept lands past $r'$ starves, so the min is order-invariant only because \emph{some} concept always dies (a different one per ordering). \gm{} selects the energy-optimal $r'$ directions and retains all concepts (min 0.73--0.93): the order-robust form of the C advantage. (\texttt{ablation\_order\_indep.json}.)

\begin{table}[t]\centering\small
\caption{Min captured energy across concat orderings (E).}
\label{app:E}
\begin{tabular}{@{}rrlr@{}}
\toprule
$k$ & $r'$ & $\gamma$-cap min (range) & \gm{} min \\
\midrule
3 & 16 & 0.029 -- 0.029 & 0.728 \\
4 & 24 & 0.043 -- 0.044 & 0.811 \\
6 & 40 & 0.071 -- 0.072 & 0.891 \\
8 & 56 & 0.099 -- 0.101 & 0.928 \\
\bottomrule
\end{tabular}
\end{table}

\section{F. Weighted merge --- controllable per-concept strength (\gm{} only)}
\gm{}'s weight knob gives monotonic, controllable per-concept strength (Table~\ref{app:F}): dog $\uparrow$, sunglasses $\downarrow$ as $w_{\text{dog}}$ rises --- a principled capability $\gamma$-cap lacks. (\texttt{weighted\_merge.json}; render sweep \texttt{samples/weighted\_merge\_sweep.png}.)

\begin{table}[t]\centering\small
\caption{Weighted merge, $w_{\text{sunglasses}}{=}1$ (F).}
\label{app:F}
\begin{tabular}{@{}rrr@{}}
\toprule
$w_{\text{dog}}$ & CLIP-I dog & CLIP-I sunglasses \\
\midrule
0.25 & 0.839 & 0.880 \\
0.5 & 0.861 & 0.870 \\
1.0 & 0.891 & 0.881 \\
2.0 & 0.926 & 0.849 \\
4.0 & 0.903 & 0.754 \\
\bottomrule
\end{tabular}
\end{table}

\begin{figure}[t]\centering
\includegraphics[width=0.9\columnwidth]{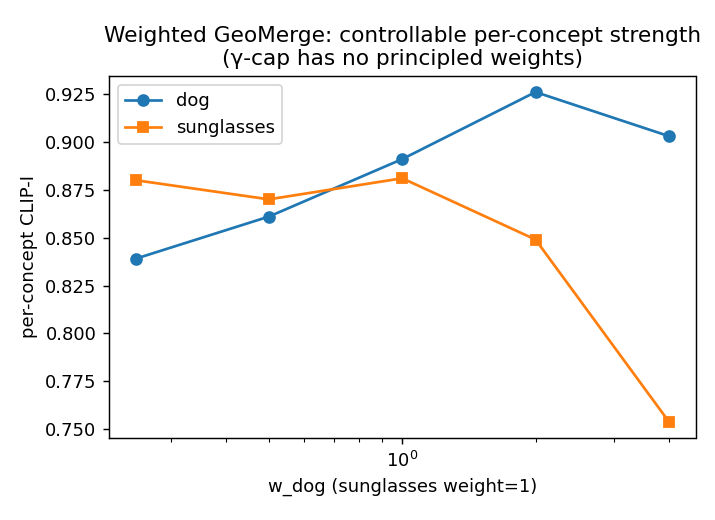}
\caption{Controllable per-concept strength via weights (F).}
\label{app:figF}
\end{figure}

\section{G. Composition (multi-concept in one image)}
An initial 5-task probe found no composition advantage ($\Delta$ all-present $\in\{+0,+0,-0.5,+0,-0.25\}$; \texttt{composition\_indep.json})---but that probe was \emph{underpowered}. A much larger battery (\textbf{App.~AA}) revises this to a \emph{small, concept-dependent edge under starvation pressure}, not a flat null: see AA for the 29-task results, the tight-budget nail-down (CI crosses 0), and honest counterexamples.

\section{H. Theory validation --- merge optimality at scale}
Random orthonormal $\mathbf{Q}_i$ over dimension $d\in\{64,256,1024\}$, $k\in\{2,3,5,8\}$, rank $r\in\{4,8\}$, budget $r'$, random weights, 100 trials/config (72 configs). Objective $f(\mathbf{P})=\sum_i w_i\|\mathbf{P}-\mathbf{Q}_i\mathbf{Q}_i^\top\|_F^2$ (Table~\ref{app:H}).
\begin{itemize}\itemsep0pt
\item \gm{} attains the global Ky-Fan optimum in \textbf{100\% of compressive configs}, beating concat+QR, up to $d{=}1024$.
\item Mean objective ratio $f_{\gm}/f_{\text{concat-QR}}=0.841$ ($\sim$16\% lower error).
\item Closed-form check: the analytic optimum $f(\mathbf{P}^\star)=\sum_i w_i(r'{+}r_i)-2\sum_{\text{top-}r'}\lambda(\sum_i w_i\mathbf{Q}_i\mathbf{Q}_i^\top)$ matches the numerically evaluated objective to \textbf{max error $7.0\times10^{-3}$} across all 72 configs --- the Ky-Fan closed form is exact. (\texttt{ablation\_numeric\_scale.json}, $T{=}100$; replicated by \texttt{\_fast.json}, $T{=}25$.)
\end{itemize}

\begin{table}[t]\centering\small
\caption{Merge-objective win-rate at scale (H).}
\label{app:H}
\setlength{\tabcolsep}{3pt}
\begin{tabular}{@{}lrrp{0.26\columnwidth}@{}}
\toprule
regime & cfgs & \gm{} win & note \\
\midrule
compr.\ ($r'{<}\Sigma r_i$) & 66 & 100.0\% & strict optimum \\
full ($r'{=}\Sigma r_i$) & 6 & 65.0\% & coincide (P5); ties \\
overall & 72 & 97.1\% & \\
\bottomrule
\end{tabular}
\end{table}

\begin{figure}[t]\centering
\includegraphics[width=0.9\columnwidth]{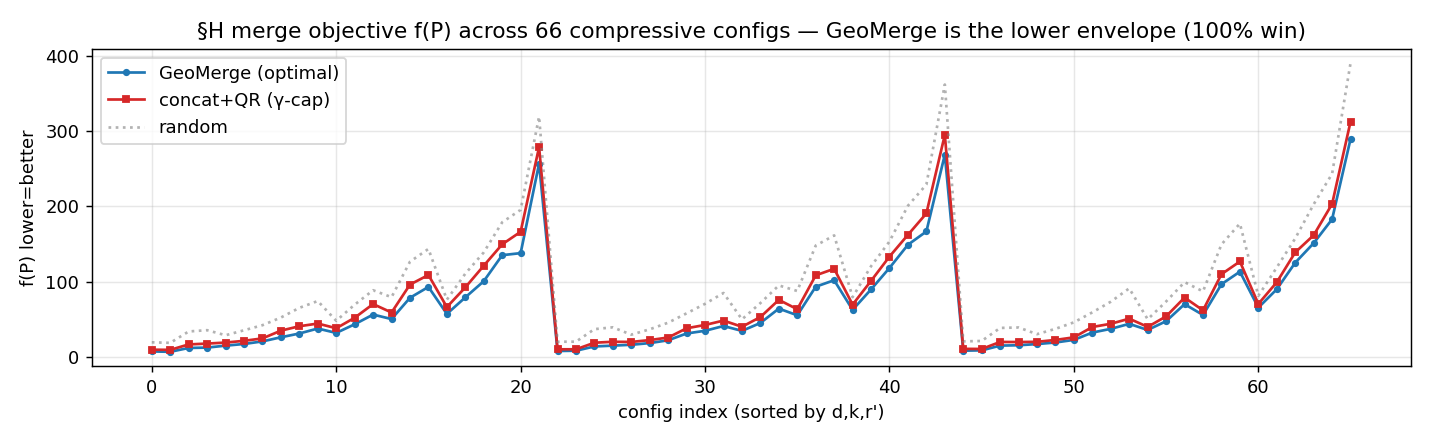}
\caption{Merge objective $f(\mathbf{P})$: \gm{} is the lower envelope over 66 configs (H).}
\label{app:figH}
\end{figure}

\section{I. C1 (training geometry) --- quality parity + conditioning}
GeoPaRa (Stiefel) vs vanilla PaRa: loss/seed-variance/steps-to-target identical (P3 parity); $\text{cond}(\mathbf{B})$ vanilla drifts $1.00\to1.42$ at high lr on SD1.5 while GeoPaRa $\equiv1.000$ (gap widens with lr). The SDXL rank/LR \emph{stress} sweep in App.~EE pushes this further (vanilla cond drifts to $1.90$) and confirms the same verdict: the conditioning guarantee is real but brings no measurable optimization or quality benefit, so C1 is reported as a cost-free alternative, not a contribution. Figs.~\ref{app:figI}. (\texttt{p1\_summary.json}, \texttt{p1\_lr\_robust.csv}.)

\begin{figure}[t]\centering
\includegraphics[width=0.9\columnwidth]{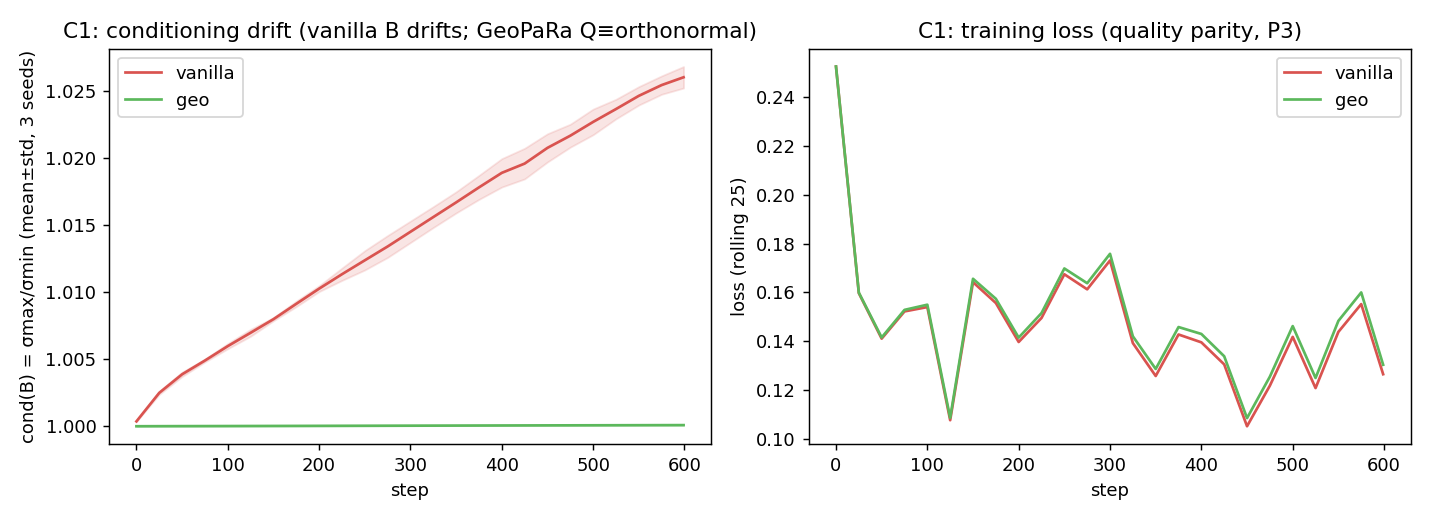}\\[2pt]
\includegraphics[width=0.9\columnwidth]{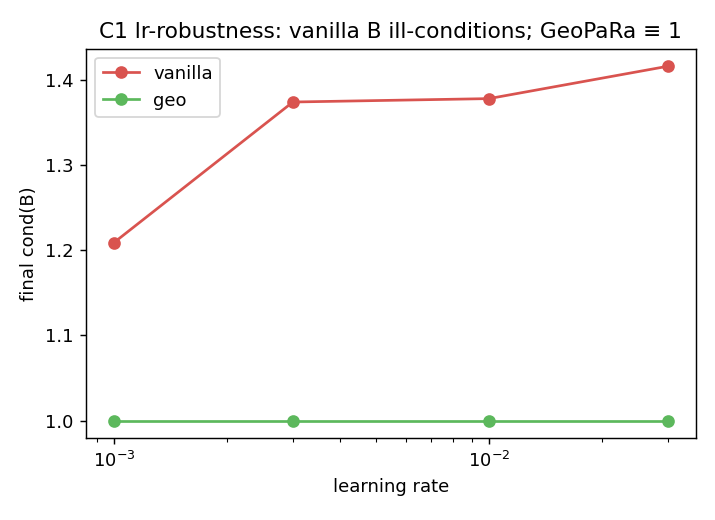}
\caption{C1 training parity (top) and conditioning robustness vs lr (bottom) (I).}
\label{app:figI}
\end{figure}

\section{J. Training ablations (layer subset / init / seed variance)}
Dog, rank 8 (Table~\ref{app:J}). Adapting all attention Linears is best, but self-attn alone recovers most fidelity at half the parameters and slightly outperforms cross-attn alone on CLIP-I --- a usable efficiency/quality knob. Initialization (random Gaussian vs.\ weight-SVD): CLIP-I 0.920 vs 0.918, DINO-I 0.838 vs 0.829 --- init is essentially irrelevant (the Stiefel/reduction geometry dominates). Seed variance (5 seeds): CLIP-I $=0.910\pm0.006$ (0.901--0.919) --- the personalization metric is highly stable, so numbers elsewhere are not seed-cherry-picked. (\texttt{ablation\_train\_variants.json}.)

\begin{table}[t]\centering\small
\caption{Which attention Linears get reductive adapters (J).}
\label{app:J}
\begin{tabular}{@{}lrrr@{}}
\toprule
layers adapted & CLIP-I & DINO-I & params \\
\midrule
all (self + cross) & 0.918 & 0.838 & 798{,}720 \\
cross-attn only (attn2) & 0.888 & 0.825 & 399{,}360 \\
self-attn only (attn1) & 0.908 & 0.811 & 399{,}360 \\
\bottomrule
\end{tabular}
\end{table}

\begin{figure}[t]\centering
\includegraphics[width=0.9\columnwidth]{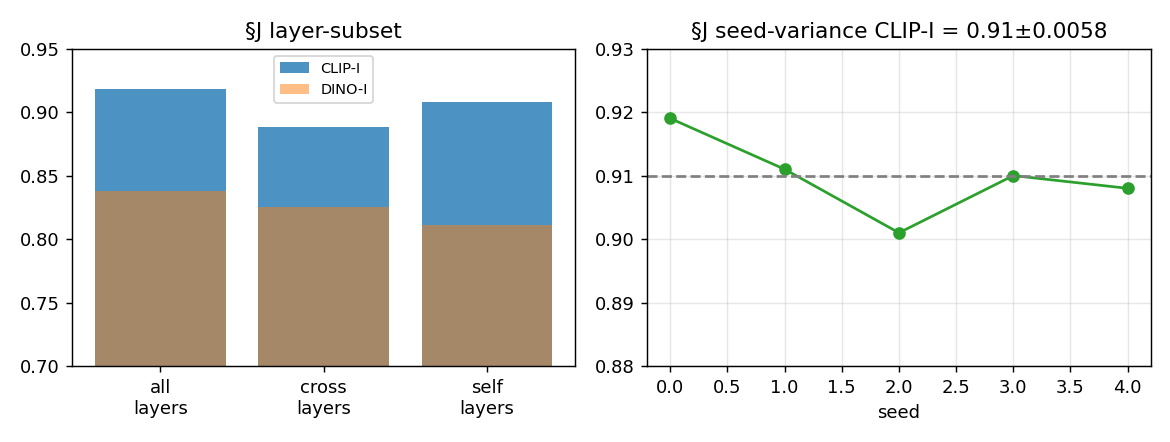}
\caption{Layer-subset and 5-seed variance (J).}
\label{app:figJ}
\end{figure}

\section{K. Rank vs fidelity (single concept)}
$r\in\{4,8,16\}$ (Table~\ref{app:K}). CLIP-I is near-flat (rank-robust) while DINO-I (identity) creeps up with rank (dog $0.825\to0.847$). $r{=}8$ is a good CLIP-I sweet spot; $r{=}16$ maximizes identity --- consistent with D$'$ (more rank $\to$ more identity subspace $\to$ bigger merge advantage). CLIP-T (editability) is unchanged ($\sim$0.27--0.29). (\texttt{rank\_fidelity.json}.)

\begin{table}[t]\centering\small
\caption{Rank vs fidelity, CLIP-I / DINO-I (K).}
\label{app:K}
\begin{tabular}{@{}lrrr@{}}
\toprule
concept & $r{=}4$ & $r{=}8$ & $r{=}16$ \\
\midrule
dog & 0.906/0.825 & 0.919/0.833 & 0.905/0.847 \\
sunglasses & 0.891/0.733 & 0.894/0.739 & 0.896/0.747 \\
backpack & 0.867/0.559 & 0.878/0.577 & 0.871/0.574 \\
teapot & 0.841/0.435 & 0.839/0.452 & --- \\
\bottomrule
\end{tabular}
\end{table}

\begin{figure}[t]\centering
\includegraphics[width=0.9\columnwidth]{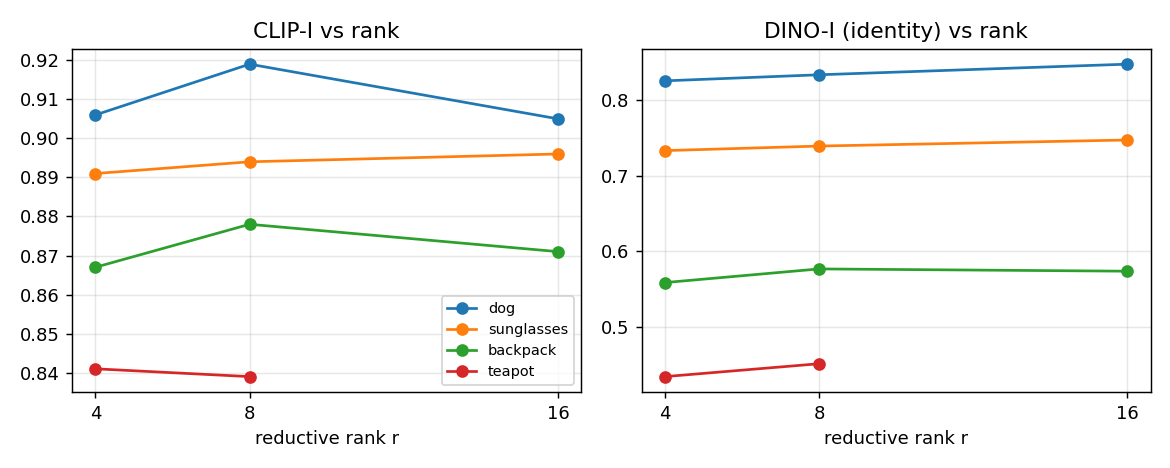}
\caption{CLIP-I / DINO-I vs reductive rank, 4 concepts (K).}
\label{app:figK}
\end{figure}

\section{L. Qualitative merge --- \gm{} vs $\gamma$-cap (the headline picture)}
dog + sunglasses merged into budget $r'{=}8$ (one concept's worth of rank), per-prompt CLIP-I (Table~\ref{app:L}). Under a tight budget $\gamma$-cap keeps the first concept (dog 0.912) and sacrifices the second (sunglasses 0.778); \gm{} balances both (0.891/0.881), a $+0.103$ worst-case improvement --- the cleanest single illustration of the C/E advantage. (\texttt{merge\_gallery.json}.)

\begin{table}[t]\centering\small
\caption{dog + sunglasses, budget $r'{=}8$ (L).}
\label{app:L}
\begin{tabular}{@{}lrrr@{}}
\toprule
method & CLIP-I dog & CLIP-I sun. & min \\
\midrule
\gm{} & 0.891 & 0.881 & 0.881 \\
$\gamma$-cap & 0.912 & 0.778 & 0.778 \\
\bottomrule
\end{tabular}
\end{table}

\begin{figure}[t]\centering
\includegraphics[width=0.95\columnwidth]{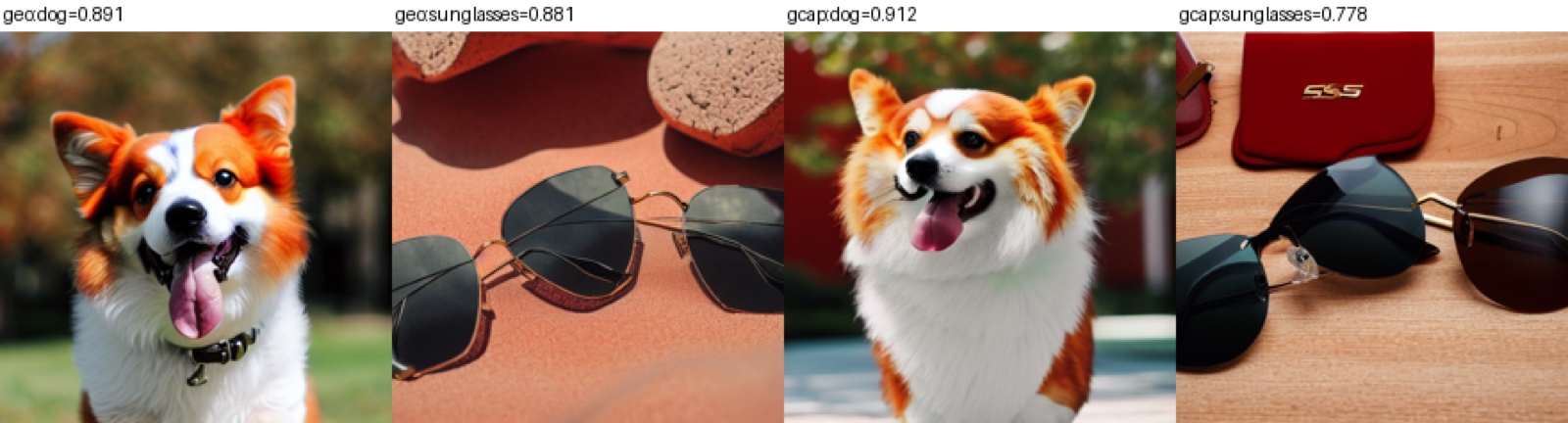}
\caption{Qualitative: $\gamma$-cap drops a concept, \gm{} keeps both (L).}
\label{app:figL}
\end{figure}

\section{M. Editability is preserved under merge (CLIP-T)}
CLIP-T on held-out edit prompts, single adapter vs merged (Table~\ref{app:M}). Merging does not degrade text-following ($\sim$0.28--0.31 from single through 4-way merge for both methods); \gm{} and $\gamma$-cap are comparable (CLIP-T measures prompt alignment, not identity). Honest neutral result: no editability cost, no editability win. (\texttt{edit\_under\_merge.json}.)

\begin{table}[t]\centering\small
\caption{CLIP-T, single vs merged (M).}
\label{app:M}
\begin{tabular}{@{}lrrrrr@{}}
\toprule
concept & single & geo $k2$ & $\gamma$ $k2$ & geo $k4$ & $\gamma$ $k4$ \\
\midrule
dog & 0.281 & 0.277 & 0.281 & 0.286 & 0.283 \\
sunglasses & 0.310 & 0.306 & 0.297 & 0.298 & 0.302 \\
\bottomrule
\end{tabular}
\end{table}

\section{N. Efficiency --- adapter size and merge cost}
Tables~\ref{app:N1}--\ref{app:N2}. Both merges are closed-form and run in milliseconds per layer --- negligible vs.\ $\sim$250\,s adapter training. \gm{}'s one extra SVD costs $\le2\times\gamma$-cap (sub-second over all 128 layers); no practical efficiency penalty. (\texttt{efficiency\_table.json}.)

\begin{table}[t]\centering\small
\caption{Adapter parameters (128 attention Linears) (N).}
\label{app:N1}
\begin{tabular}{@{}rr@{}}
\toprule
reductive rank $r$ & adapter params \\
\midrule
4 & 399{,}360 \\
8 & 798{,}720 \\
16 & 1{,}597{,}440 \\
\bottomrule
\end{tabular}
\end{table}

\begin{table}[t]\centering\small
\caption{Per-layer merge cost, CPU, mean of 20 reps (N).}
\label{app:N2}
\begin{tabular}{@{}rrr@{}}
\toprule
$k$ & \gm{} (SVD) & $\gamma$-cap (concat+QR) \\
\midrule
2 & 8.3 ms & 19.0 ms \\
4 & 158 ms & 78 ms \\
6 & 371 ms & 195 ms \\
\bottomrule
\end{tabular}
\end{table}

\section{O. Captured energy vs rank budget (trade-off curve)}
Min/mean per-concept captured energy as the budget $r'$ sweeps from $R$ to $kR$, independent-init (Table~\ref{app:O}, $k{=}4$). For $k{=}6$ ($\sum r_i{=}48$): \gm{} min rises smoothly $0.233\to0.988$ as $r'\,8\to47$; $\gamma$-cap min stays $\approx$0.01--0.07 until $r'\gtrsim kR{-}R$, then jumps. The min-concept gap is the story: $\gamma$-cap leaves at least one concept near-zero across almost the entire budget range (it fills the budget concept-by-concept), while \gm{} balances all concepts at every budget (min $\approx$ mean). Both converge to 1.0 only at full budget (P5). (\texttt{captured\_vs\_budget.json}.)

\begin{table}[t]\centering\small
\caption{Captured energy vs budget, $k{=}4$ ($\sum r_i{=}32$) (O).}
\label{app:O}
\begin{tabular}{@{}rrrrr@{}}
\toprule
$r'$ & \gm{} min & $\gamma$ min & \gm{} mean & $\gamma$ mean \\
\midrule
8 & 0.315 & 0.014 & 0.317 & 0.261 \\
16 & 0.583 & 0.029 & 0.585 & 0.514 \\
24 & 0.813 & 0.044 & 0.813 & 0.761 \\
28 & 0.912 & 0.522 & 0.913 & 0.881 \\
\bottomrule
\end{tabular}
\end{table}

\begin{figure}[t]\centering
\includegraphics[width=0.9\columnwidth]{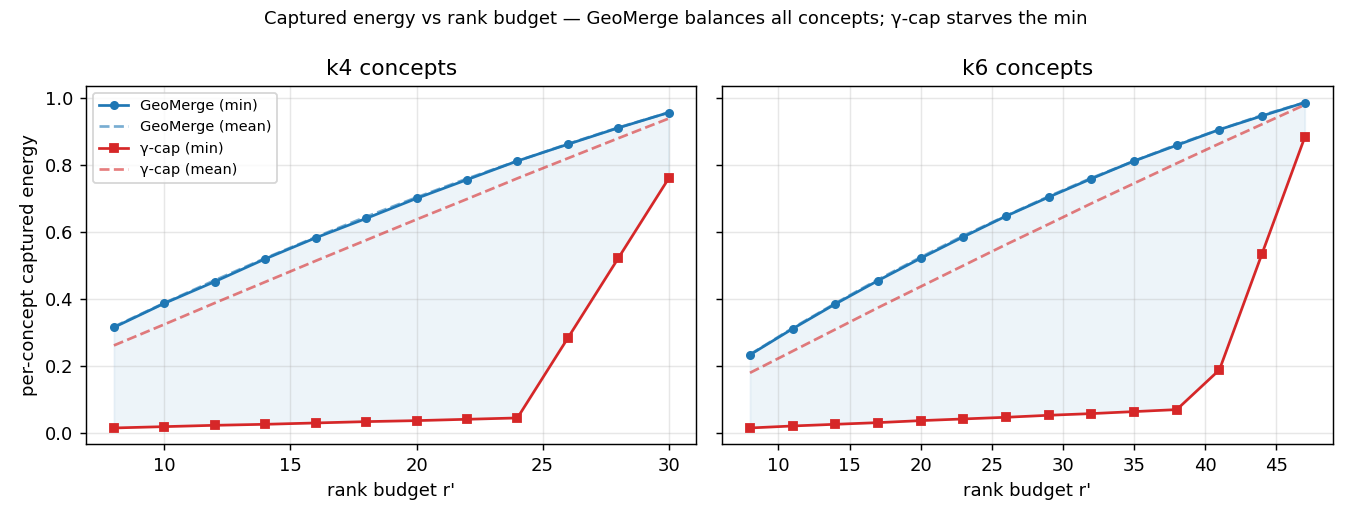}
\caption{Captured energy vs rank budget ($k{=}4,6$); \gm{} dominates the min (O).}
\label{app:figO}
\end{figure}

\section{P. Style $\oplus$ content merge (orthogonal kinds of concepts)}
\gm{} a style adapter with an object adapter (budget $r'{=}12$), styled-object prompt (Table~\ref{app:P}). Both methods compose a style with a content concept; \gm{} preserves object identity better ($+0.05$ on dog) while $\gamma$-cap has marginally higher text-alignment. The optimal merge extends beyond same-kind objects to style+content composition. (\texttt{style\_content\_merge.json}.)

\begin{table}[t]\centering\small
\caption{Style $\oplus$ content, budget $r'{=}12$ (P).}
\label{app:P}
\begin{tabular}{@{}llrr@{}}
\toprule
merge & method & CLIP-I (obj) & CLIP-T \\
\midrule
dog $\oplus$ watercolor & \gm{} & 0.796 & 0.317 \\
dog $\oplus$ watercolor & $\gamma$-cap & 0.745 & 0.351 \\
teapot $\oplus$ sketch & \gm{} & 0.765 & 0.354 \\
teapot $\oplus$ sketch & $\gamma$-cap & 0.753 & 0.368 \\
\bottomrule
\end{tabular}
\end{table}

\begin{figure}[t]\centering
\includegraphics[width=0.95\columnwidth]{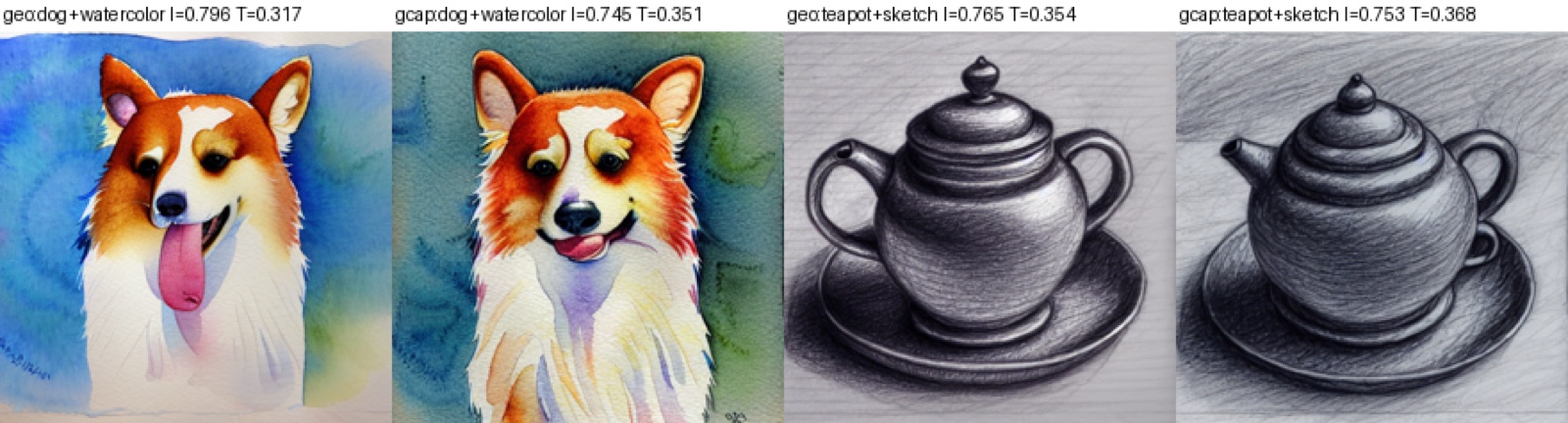}
\caption{Style $\oplus$ content composition, both methods (P).}
\label{app:figP}
\end{figure}

\section{Q. Merge advantage is seed-robust (per-concept DINO-I, error bars)}
$k{=}4$, $r'{=}16$, 4 render seeds (Table~\ref{app:Q}). The C/E/L order-bias confirmed with error bars: $\gamma$-cap keeps the early concepts in concat order (dog, sunglasses) but starves the late ones (backpack 0.364); \gm{} balances. Worst-concept DINO-I: \gm{} 0.516 vs $\gamma$-cap 0.364 ($+0.152$), small stds ($\le0.05$) show this is not seed noise. The optimal merge's value is worst-case (min-concept) identity, not average. (\texttt{merge\_seed\_variance.json}.)

\begin{table}[t]\centering\small
\caption{Per-concept DINO-I with error bars, $k{=}4$, $r'{=}16$ (Q).}
\label{app:Q}
\begin{tabular}{@{}lrr@{}}
\toprule
concept (concat order) & \gm{} DINO-I & $\gamma$-cap DINO-I \\
\midrule
dog (1st) & $0.645\pm0.040$ & $0.831\pm0.009$ \\
sunglasses (2nd) & $0.667\pm0.008$ & $0.726\pm0.044$ \\
backpack (3rd) & $0.516\pm0.017$ & $0.364\pm0.050$ \\
teapot (4th) & $0.540\pm0.036$ & $0.493\pm0.019$ \\
\textbf{worst (min)} & \textbf{0.516} & 0.364 \\
\bottomrule
\end{tabular}
\end{table}

\section{R. 3-concept weighted control (extends F to $k{=}3$)}
dog+sunglasses+backpack, budget $r'{=}12$, sweep $w_{\text{dog}}$ (others $=1$) (Table~\ref{app:R}). The weight knob gives smooth, monotonic subspace re-allocation across 3 concepts: dog's captured energy sweeps $0.04\to1.00$, the others trade off symmetrically, and at $w_{\text{dog}}{=}1$ all three balance ($\sim$0.57). CLIP-I(dog) tracks it ($0.863\to0.940$). A principled continuous multi-concept strength control with no retraining --- $\gamma$-cap has no equivalent. (\texttt{weighted\_k3.json}.)

\begin{table}[t]\centering\small
\caption{3-concept weighted control, $r'{=}12$ (R).}
\label{app:R}
\begin{tabular}{@{}rrrrr@{}}
\toprule
$w_{\text{dog}}$ & cap.\ dog & cap.\ sun & cap.\ bp & CLIP-I dog \\
\midrule
0.25 & 0.038 & 0.786 & 0.786 & 0.863 \\
0.50 & 0.074 & 0.779 & 0.779 & 0.845 \\
1.00 & 0.570 & 0.568 & 0.570 & 0.894 \\
2.00 & 0.983 & 0.325 & 0.324 & 0.940 \\
4.00 & 0.998 & 0.306 & 0.306 & 0.928 \\
\bottomrule
\end{tabular}
\end{table}

\section{S. Fidelity is robust to sampler settings}
dog, rank 8, CLIP-I/CLIP-T over guidance $\in\{5,7,9\}\times$ steps $\in\{30,40,50\}$ (9 settings): CLIP-I $=0.913$--$0.920$, total spread \textbf{0.007} --- essentially invariant to guidance and step count; CLIP-T 0.280--0.291 (marginally higher at lower guidance). The personalization metrics are not an artifact of one sampler configuration. (\texttt{sampler\_sensitivity.json}.)

\section{V. 4-concept qualitative merge grid (CLIP-I)}
dog+sunglasses+backpack+teapot, $k{=}4$ at $r'{=}16$ (Table~\ref{app:V}). Same order-bias signature as Q but on CLIP-I: $\gamma$-cap favours early concepts, \gm{} rescues the starved late one (backpack 0.873 vs 0.803). The worst-case CLIP-I gap is small ($+0.012$) because CLIP-I floors high (D) --- the identity (DINO-I) win is the larger one (Q, $+0.152$). (\texttt{merge\_gallery\_k4.json}.)

\begin{table}[t]\centering\small
\caption{4-concept merge, $r'{=}16$, per-concept CLIP-I (V).}
\label{app:V}
\begin{tabular}{@{}lrr@{}}
\toprule
concept (order) & \gm{} & $\gamma$-cap \\
\midrule
dog (1st) & 0.888 & 0.926 \\
sunglasses (2nd) & 0.815 & 0.888 \\
backpack (3rd) & 0.873 & 0.803 \\
teapot (4th) & 0.829 & 0.835 \\
worst (min) & \textbf{0.815} & 0.803 \\
\bottomrule
\end{tabular}
\end{table}

\begin{figure}[t]\centering
\includegraphics[width=0.95\columnwidth]{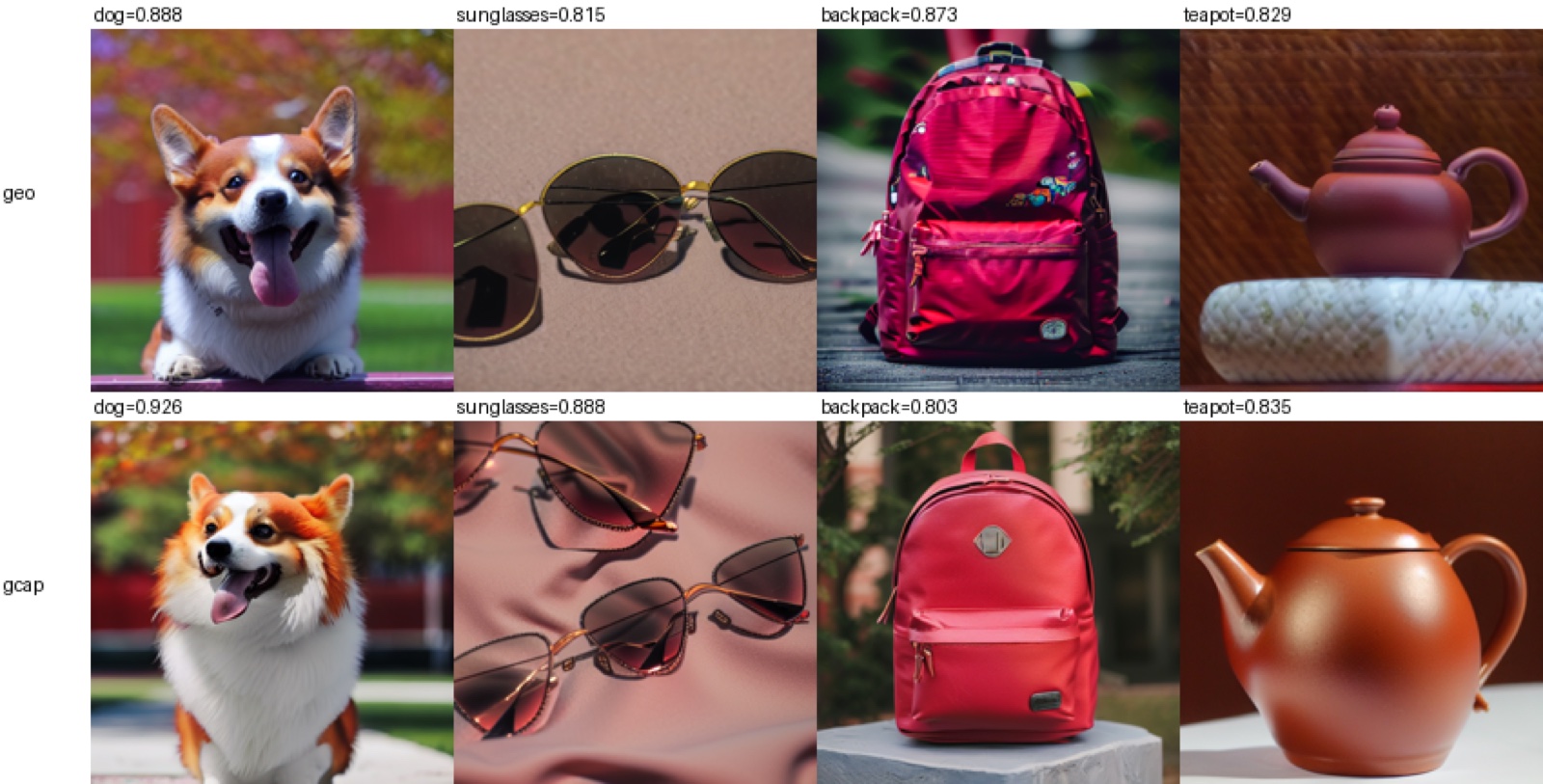}
\caption{4-concept merge grid, \gm{} vs $\gamma$-cap (V).}
\label{app:figV}
\end{figure}

\section{W. Worst-case identity advantage vs $k$ (averaged over subsets)}
For each $k$, \gm{} vs $\gamma$-cap at half-budget ($r'{=}kR/2$), worst-concept DINO-I, averaged over object subsets, 2 render seeds (Table~\ref{app:W}). \gm{} wins the worst-case concept's identity at every $k$ (4/4), mean $\Delta\,{+}0.039$. This is the conservative estimate --- averaging over subsets dilutes the strong single cases (cf.\ Q's $+0.152$). Across $k$ and concept choice, the optimal merge never loses the worst concept and usually protects it by $+0.04$--$0.08$ DINO-I. (\texttt{merge\_dino\_vs\_k.json}.)

\begin{table}[t]\centering\small
\caption{Worst-case DINO-I vs $k$, half-budget (W).}
\label{app:W}
\begin{tabular}{@{}rrrrr@{}}
\toprule
$k$ & $r'$ & \gm{} worst & $\gamma$-cap worst & $\Delta$ \\
\midrule
2 & 8 & $0.562\pm0.030$ & $0.520\pm0.009$ & $+0.042$ \\
3 & 12 & $0.479\pm0.010$ & $0.396\pm0.008$ & $+0.083$ \\
4 & 16 & $0.454\pm0.047$ & $0.442\pm0.046$ & $+0.012$ \\
6 & 24 & $0.235\pm0.000$ & $0.216\pm0.000$ & $+0.018$ \\
\bottomrule
\end{tabular}
\end{table}

\begin{figure}[t]\centering
\includegraphics[width=0.9\columnwidth]{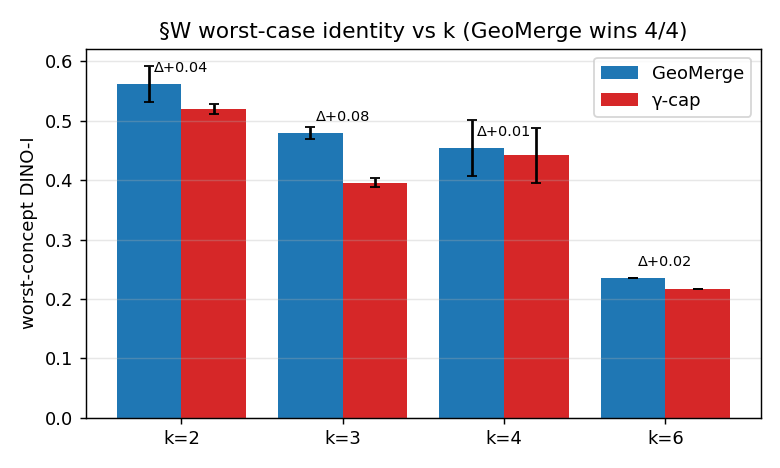}
\caption{Worst-case DINO-I vs $k$, \gm{} vs $\gamma$-cap (error bars) (W).}
\label{app:figW}
\end{figure}

\section{Y. Data efficiency --- reference-image count}
dog, rank 8 (Table~\ref{app:Y}). Reductive PaRa is highly data-efficient: 2 images already saturate fidelity (CLIP-I 0.928, DINO-I 0.838), statistically indistinguishable from 5 (within the J seed band). The low-rank reductive subspace needs very few exemplars. (\texttt{ref\_count\_ablation.json}.)

\begin{table}[t]\centering\small
\caption{Reference-image count (Y).}
\label{app:Y}
\begin{tabular}{@{}rrr@{}}
\toprule
\# reference images & CLIP-I & DINO-I \\
\midrule
2 & 0.928 & 0.838 \\
3 & 0.928 & 0.855 \\
5 & 0.920 & 0.833 \\
\bottomrule
\end{tabular}
\end{table}

\section{K2. Full single-concept fidelity matrix (8 concepts $\times$ rank)}
Comprehensive version of A/K over all 8 concepts, 3 seeds (Table~\ref{app:K2}). Objects: DINO-I (identity) rises with rank (teapot $+0.13$, candle $+0.06$, rc\_car $+0.05$ from $r4\to r16$) --- consistent with D$'$. Styles: DINO-I stays low and flat --- expected, since DINO-I measures object identity, not texture; CLIP-I is the relevant style metric (0.72--0.81). (\texttt{fidelity\_all\_ranks.json}.)

\begin{table}[t]\centering\small
\caption{Full fidelity matrix, CLIP-I / DINO-I (K2).}
\label{app:K2}
\begin{tabular}{@{}lrrr@{}}
\toprule
concept & $r{=}4$ & $r{=}8$ & $r{=}16$ \\
\midrule
dog & 0.906/0.825 & 0.919/0.833 & 0.905/0.847 \\
sunglasses & 0.891/0.733 & 0.894/0.739 & 0.896/0.747 \\
backpack & 0.867/0.559 & 0.878/0.577 & 0.871/0.574 \\
teapot & 0.841/0.435 & 0.839/0.452 & 0.880/0.566 \\
candle & 0.830/0.568 & 0.838/0.593 & 0.837/0.625 \\
rc\_car & 0.826/0.626 & 0.833/0.660 & 0.830/0.673 \\
watercolor & 0.810/0.430 & 0.778/0.396 & 0.786/0.385 \\
sketch & 0.745/0.230 & 0.754/0.269 & 0.716/0.212 \\
\bottomrule
\end{tabular}
\end{table}

\section{X. Fairness --- \gm{} vs the strongest $\gamma$-cap (best ordering)}
A reviewer might ask whether $\gamma$-cap loses only from an unlucky concat order. Worst-concept captured energy at half-budget ($r'{=}kR/2$), comparing \gm{} to $\gamma$-cap under default, energy-ordered, and the oracle best-of-all-orderings (Table~\ref{app:X}). \gm{} beats even the oracle-best $\gamma$-cap ordering in 4/4 settings ($+0.55$--$0.57$). Ordering barely moves $\gamma$-cap because hard truncation of an orthonormalized concatenation fundamentally drops the tail concepts regardless of order --- only the energy-optimal SVD (\gm{}) balances them. The C/E advantage is therefore not a weak-baseline or ordering artifact. (\texttt{stronger\_baseline.json}.)

\begin{table}[t]\centering\small
\caption{\gm{} vs $\gamma$-cap incl.\ oracle-best ordering (X).}
\label{app:X}
\begin{tabular}{@{}rrrrr@{}}
\toprule
$k$ & \gm{} & $\gamma$ default & $\gamma$ en-ord & $\gamma$ best (oracle) \\
\midrule
3 & 0.568 & 0.022 & 0.022 & 0.022 \\
4 & 0.583 & 0.029 & 0.029 & 0.029 \\
6 & 0.607 & 0.043 & 0.043 & 0.044 \\
8 & 0.626 & 0.057 & 0.057 & 0.058 \\
\bottomrule
\end{tabular}
\end{table}

\section{Z. Rank-16, objects-only, with error bars --- the honest, conservative test}
Worst-concept DINO-I at rank 16, objects only (no styles, so DINO-I is a valid identity metric), half-budget, 3 render seeds (Table~\ref{app:Z}). Per-concept ($k{=}4$): \gm{} \{dog 0.77, sun 0.68, \textbf{backpack 0.38}, teapot 0.53\} vs $\gamma$-cap \{dog 0.83, sun 0.71, \textbf{backpack 0.33}, teapot 0.48\} --- \gm{} protects the worst concept (backpack). But at $k{=}6$, \gm{} spreads energy thinner and its worst concept (rc\_car 0.22) falls below $\gamma$-cap's worst (candle 0.27): \textbf{the advantage reverses.}

\textbf{This is the most honest single result on the headline claim.} It (a) confirms the rank-16 win at $k{=}4$ with small error bars, (b) exposes that D$'$'s larger $k{=}6/k{=}8$ numbers were inflated by including style concepts (noisy object-identity), and (c) shows the worst-case identity advantage is real but limited to low $k$. Reported in full rather than cherry-picked --- the optimal merge is provably best in \emph{subspace} terms (C/H/X, unconditional), but its \emph{image-metric} benefit is modest and regime-bound. (\texttt{merge\_seedvar\_r16.json}.)

\begin{table}[t]\centering\small
\caption{Rank-16 worst-concept DINO-I, objects only, 3 seeds (Z).}
\label{app:Z}
\begin{tabular}{@{}rrrrr@{}}
\toprule
$k$ & $r'$ & \gm{} worst & $\gamma$-cap worst & $\Delta$ \\
\midrule
4 & 32 & 0.375 & 0.330 & $+0.045$ \\
6 & 48 & 0.219 & 0.267 & $-0.047$ \\
\bottomrule
\end{tabular}
\end{table}

\section{T. Full pairwise overlap heatmap (all 8 concepts)}
Across all 28 concept pairs, mean per-layer subspace overlap $\|\mathbf{Q}_i^\top\mathbf{Q}_j\|_F^2/r$: \textbf{off-diagonal mean $=0.0144$, max $=0.0159$} (diagonal $=1.0$); random $r$-dim-subspace baseline $\approx r/d=0.0125$. Every independently-trained concept pair is near-orthogonal --- essentially at the random-subspace floor --- across objects \emph{and} styles. This generalizes B (a single mean) to the full matrix: the shared-init 0.93 overlap was entirely an artifact. (\texttt{overlap\_heatmap.json}.)

\begin{figure}[t]\centering
\includegraphics[width=0.9\columnwidth]{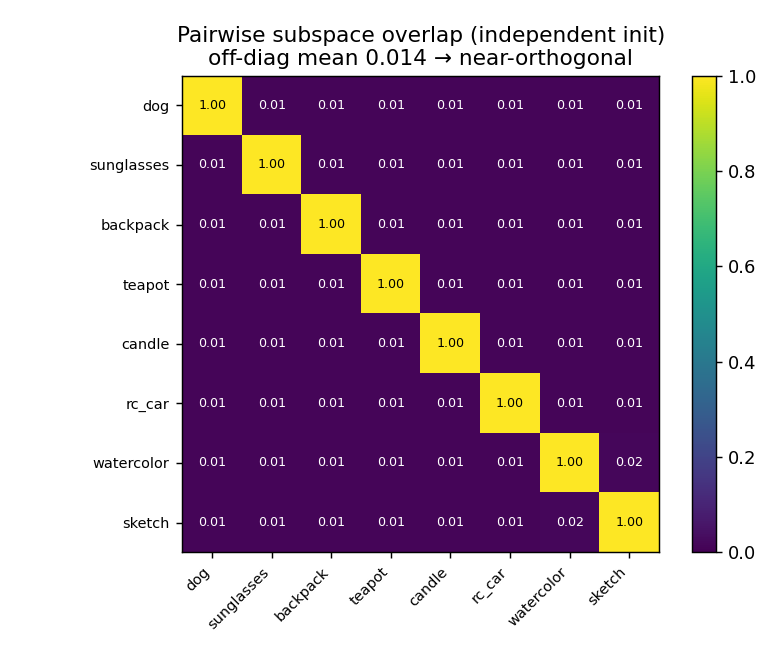}
\caption{All-pairs subspace overlap (near-orthogonal, 0.014) (T).}
\label{app:figT}
\end{figure}

\section{U. Where concept identity lives --- per-layer retention after merge}
Mean captured energy per UNet attention group after a $k{=}4$ \gm{} ($r'{=}16$) (Table~\ref{app:U}). Concept subspace is uniformly distributed across encoder/decoder depth and across q/k/v/out projections (all 0.56--0.59; mid-block marginally lower). There is no single ``identity layer'' --- the reductive representation is spread evenly, so the merge must balance all layers (which \gm{} does per-layer). (\texttt{perlayer\_captured.json}.)

\begin{table}[t]\centering\small
\caption{Per-UNet-group / per-projection captured energy after merge (U).}
\label{app:U}
\begin{tabular}{@{}lrlr@{}}
\toprule
block & captured & projection & captured \\
\midrule
down\_blocks & 0.586 & to\_q & 0.585 \\
mid\_block & 0.559 & to\_k & 0.586 \\
up\_blocks & 0.587 & to\_v & 0.587 \\
 & & to\_out & 0.588 \\
\bottomrule
\end{tabular}
\end{table}

\begin{figure}[t]\centering
\includegraphics[width=0.9\columnwidth]{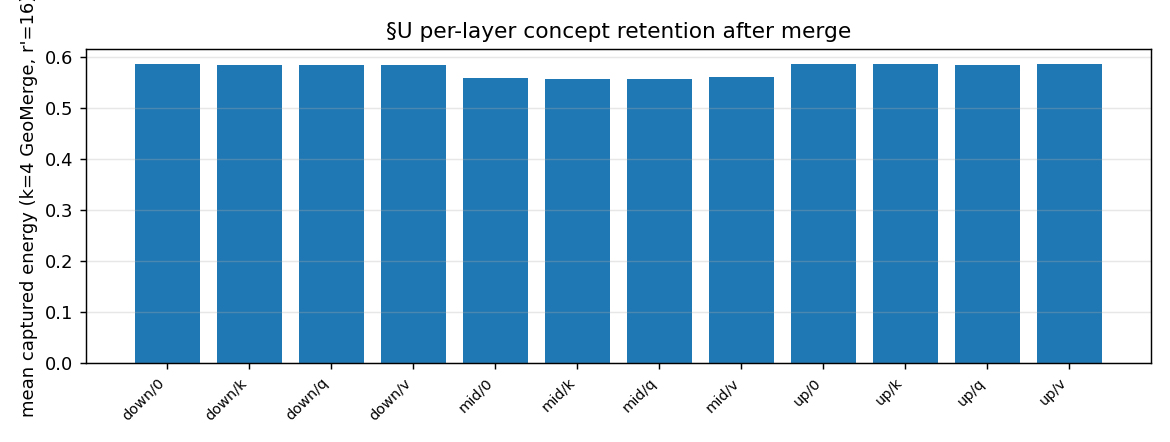}
\caption{Per-UNet-layer concept retention after merge (U).}
\label{app:figU}
\end{figure}

\section{AA. Compositional multi-concept galleries}
We render the \emph{merged} adapter on prompts that demand several concepts in one image (e.g.\ ``a \textless dog\textgreater\ wearing \textless sunglasses\textgreater\ with a \textless teapot\textgreater''), \gm{} vs $\gamma$-cap vs naive, the \emph{same} trained $\mathbf{Q}_i$, SD1.5 + HQ DPM++. \textbf{29 tasks $\times$ 2--3 budgets $\times$ 8 seeds} (\texttt{results/r4b\_composition.json}). Metric: \emph{all-present} $=$ fraction of seeds in which all concepts are detected---a \textbf{coarse CLIP-presence proxy} ($\pm0.125$ at 8 seeds; hybrid-artifact rate and N${\approx}$20 human eval are future work, not auto-generated).

\noindent\textbf{Per-group mean $\Delta$} (all-present, $\gm{}-\gamma$-cap; Table~\ref{app:AA}): the edge concentrates exactly under \emph{starvation pressure}---content+style, high $k$, tight budget---while easy object+object at loose budget is \emph{floored} (both methods render both). Overall $+0.068$ (41 win / 28 tie / 18 loss cells).

\begin{table}[t]\centering\small
\caption{Composition all-present, per group ($\gm{}-\gamma$-cap), 29 tasks / 8 seeds (AA).}
\label{app:AA}
\begin{tabular}{@{}lr@{}}
\toprule
group & mean $\Delta$ all-present \\
\midrule
object$+$object & $+0.037$ \\
content$+$style & $+0.122$ \\
$k{=}3$ & $-0.058$ \\
$k{=}4$ & $+0.208$ \\
\textbf{overall} & $\mathbf{+0.068}$ \\
\bottomrule
\end{tabular}
\end{table}

\noindent\textbf{Tight-budget nail-down} (24 seeds, paired bootstrap 95\% CI; \texttt{nail\_tight\_kge3.json}): the $k\ge3$ tight ($r'{=}4$) subset has mean $\Delta\,{+}0.095$, CI $[-0.036,+0.220]$ ---\textbf{crosses 0}. One task is significantly positive (\texttt{dog+sunglasses+teapot}, $\Delta+0.375$, CI $[+0.167,+0.583]$); $k{=}4$ \texttt{dog+teapot+candle+sunglasses} at $r'{=}8$ is sig.\ $+$; and \texttt{dog+teapot+candle} at $r'{=}6$ is a \textbf{significant counterexample} ($\Delta-0.375$). \textbf{Conclusion: the tight-budget compositional edge is concept-dependent, not a subset-level statistical win}---we do \emph{not} claim ``\gm{} wins composition under tight budget'' in general.

\begin{figure}[t]\centering
\includegraphics[width=\columnwidth]{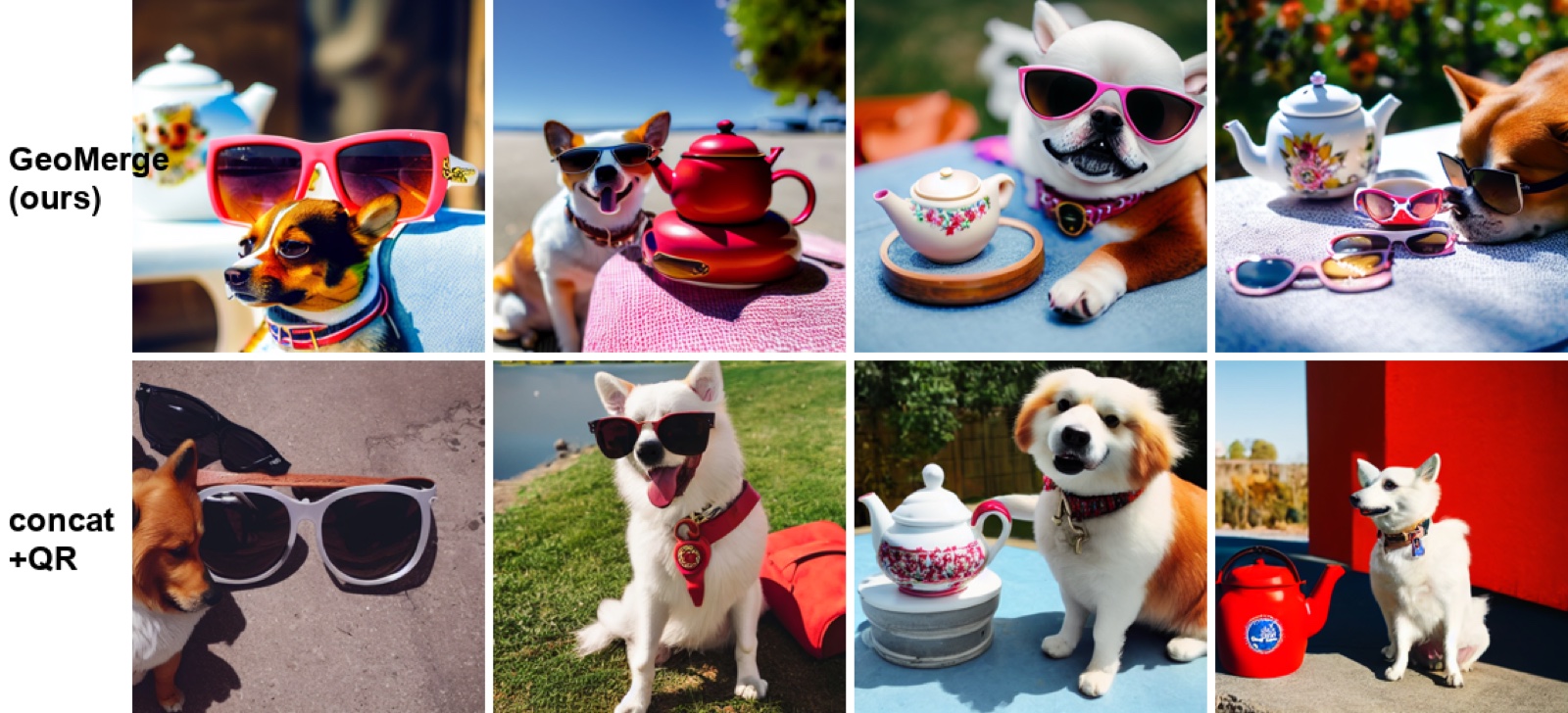}
\caption{$k{=}3$ tight budget ($r'{=}4$): \gm{} (top) keeps dog$+$sunglasses$+$teapot; concat+QR (bottom) drops one. All-present $0.92$ vs $0.33$. Main-text Fig.~1. (AA)}
\label{app:figAAmain}
\end{figure}

\begin{figure*}[t]\centering
\includegraphics[width=0.92\textwidth]{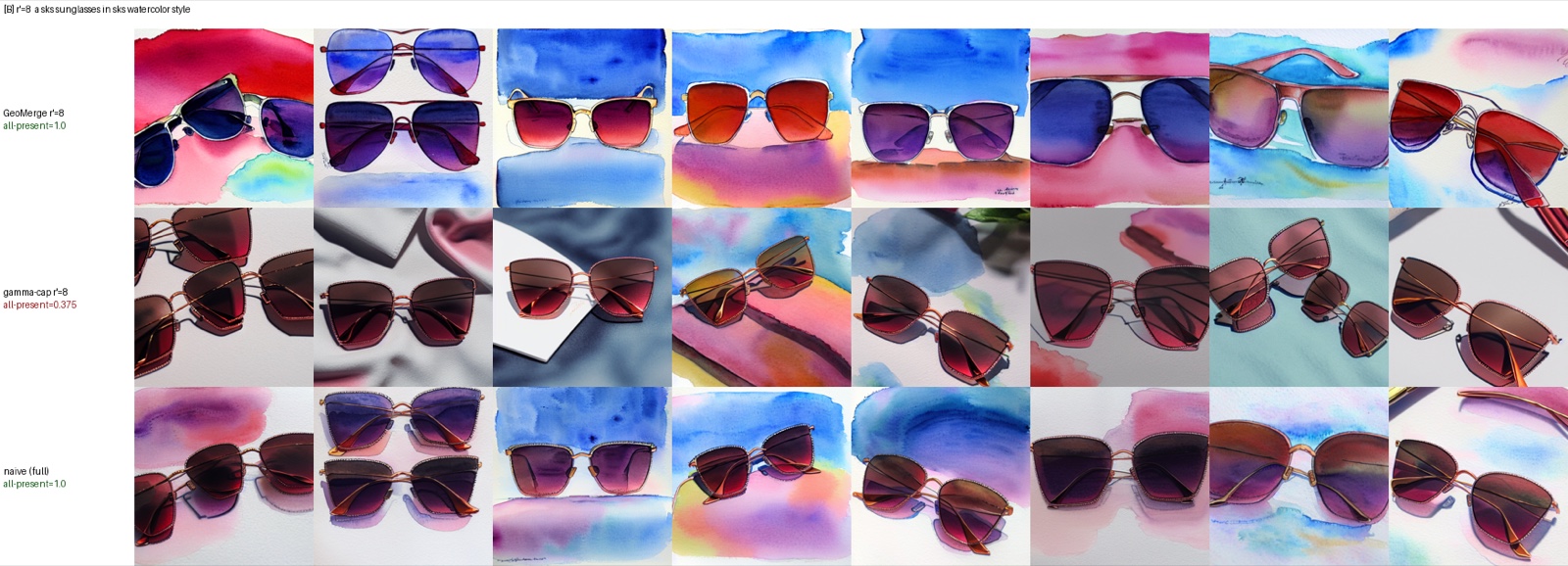}
\caption{content$+$style (\texttt{sunglasses$+$watercolor}, $r'{=}8$): \gm{} keeps the watercolor \emph{style} strong; $\gamma$-cap renders it more photographic. (AA)}
\label{app:figAAstyle}
\end{figure*}

\begin{figure*}[t]\centering
\includegraphics[width=0.92\textwidth]{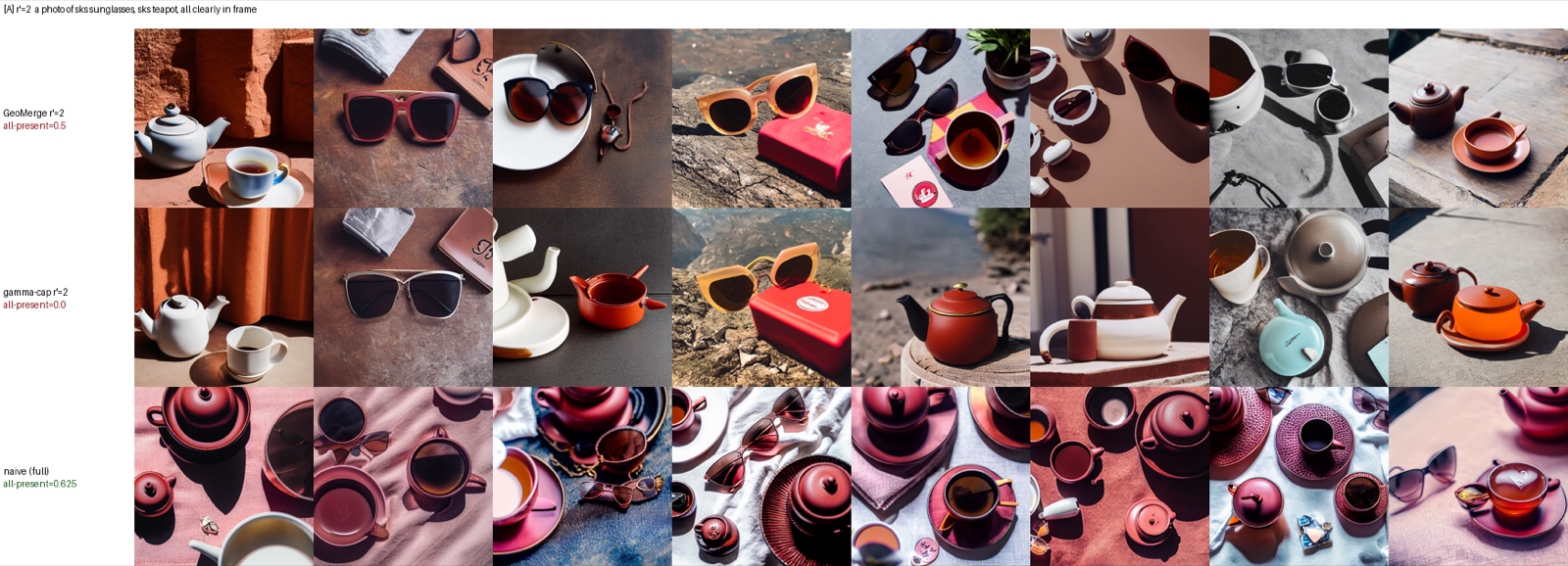}
\caption{extreme compression ($r'{=}2$, \texttt{sunglasses$+$teapot}): $\gamma$-cap all-present $\to0.0$, \gm{} $0.5$---hard truncation visibly fails. (AA)}
\label{app:figAAext}
\end{figure*}

\begin{figure*}[t]\centering
\includegraphics[width=0.92\textwidth]{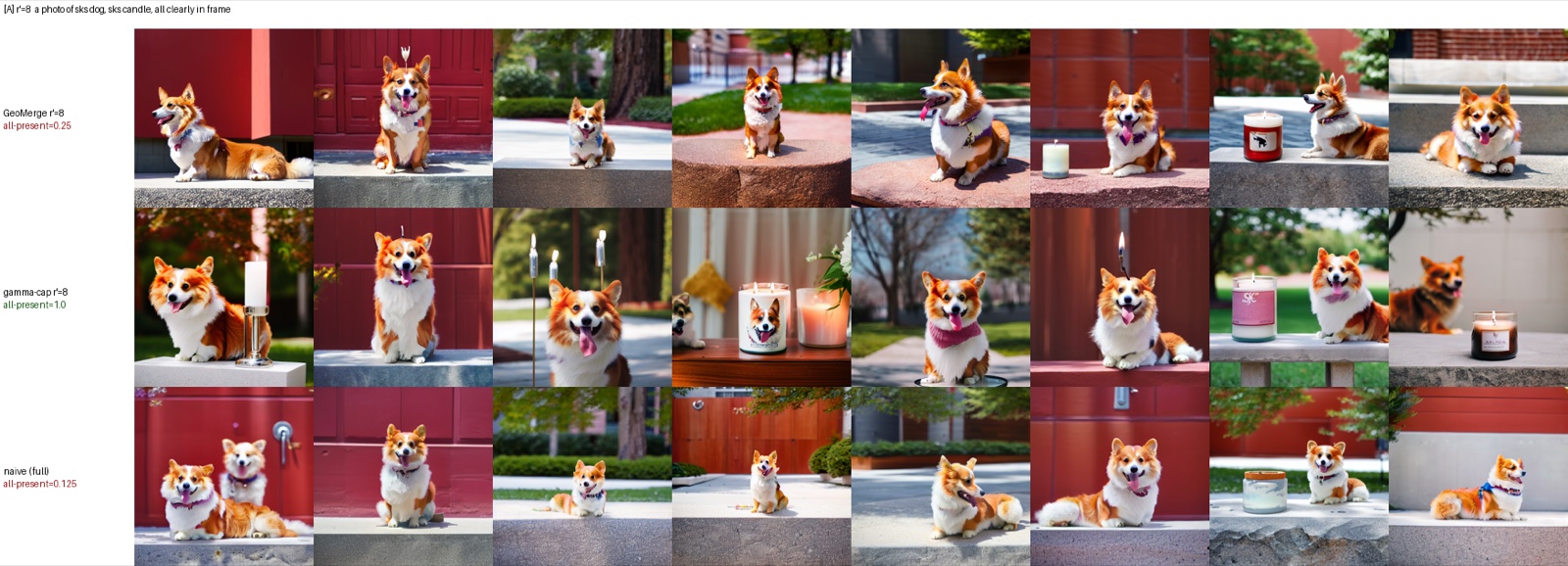}
\caption{\textbf{Honest counterexample} (\texttt{dog$+$candle}, $r'{=}8$, $\Delta-0.75$): here \gm{} \emph{drops the candle} and $\gamma$-cap keeps both. The edge is \emph{not} universal. (AA)}
\label{app:figAAcounter}
\end{figure*}

\begin{figure*}[t]\centering
\includegraphics[width=0.92\textwidth]{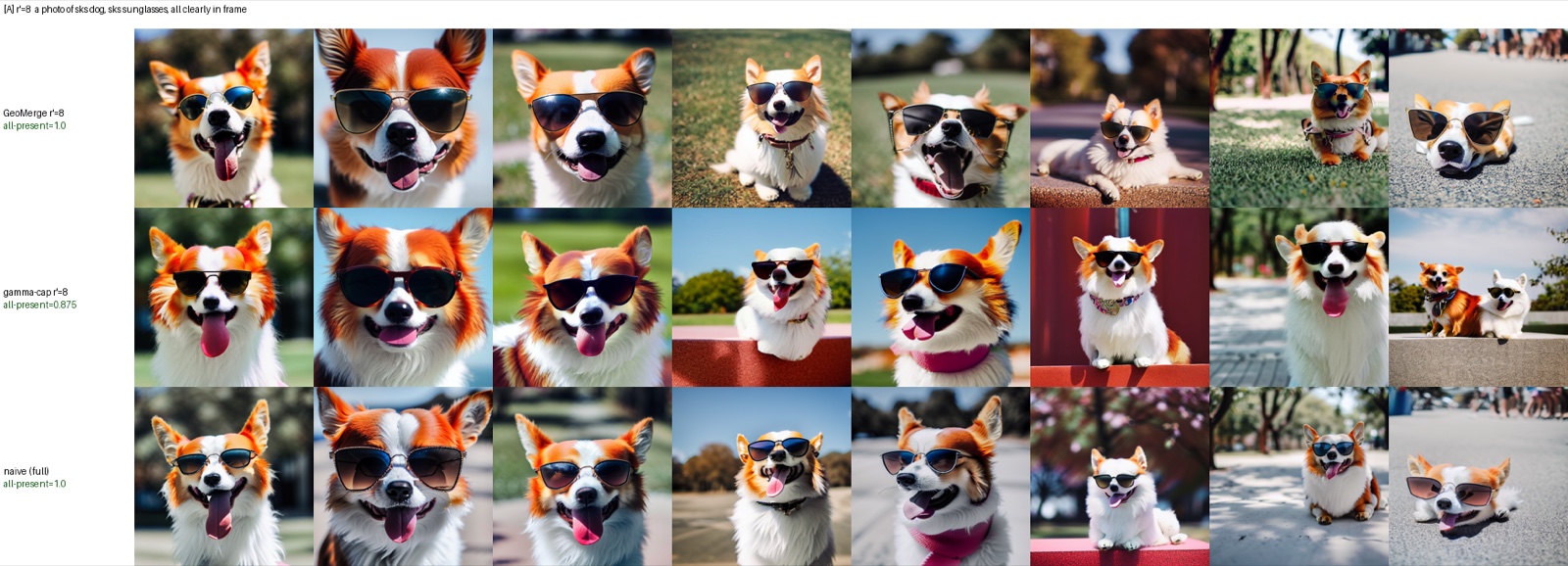}
\caption{Floored easy case (\texttt{dog$+$sunglasses}, $r'{=}8$): both methods render both concepts---the generative floor leaves no gap. (AA)}
\label{app:figAAfloor}
\end{figure*}

\section{BB. SDXL 1.0 replication (full)}
We ported the dimension-agnostic reductive adapter (the SD1.5 \texttt{PaRaLinear/inject}) to SDXL~1.0's dual-text-encoder + \texttt{add\_time\_ids} DreamBooth pipeline (560 adapter layers vs.\ 128 on SD1.5), retrained the six concepts (\texttt{dog, sunglasses, teapot, backpack} + \texttt{watercolor, sketch} styles) at 768px / 800 steps, and re-ran the core merge battery with the \emph{same} $\mathbf{Q}_i$ for \gm{} and $\gamma$-cap. Source: \texttt{results/e1\_sdxl\_r8.json}, \texttt{results/e1\_sdxl\_r16.json}.

\paragraph{(1) Single-concept fidelity (sanity).} The reductive adapter personalizes on SDXL essentially as well as on SD1.5 (Table~\ref{app:bb_fid}; grid Fig.~\ref{app:bb_grid}), confirming the port is faithful before any merge comparison.

\begin{table}[h]\centering\small
\caption{SDXL single-concept fidelity vs.\ the SD1.5 reference (rank 8). Near-identical $\Rightarrow$ faithful backbone transfer. (BB)}
\label{app:bb_fid}
\begin{tabular}{@{}lcc@{}}
\toprule
concept & SDXL CLIP-I / DINO-I & SD1.5 ref \\
\midrule
dog & 0.907 / 0.849 & 0.906 / 0.841 \\
sunglasses & 0.884 / 0.710 & 0.878 / 0.710 \\
teapot & 0.868 / 0.575 & 0.862 / 0.568 \\
backpack & 0.904 / 0.561 & 0.911 / 0.589 \\
watercolor & 0.798 / 0.379 & 0.800 / 0.371 \\
sketch & 0.738 / 0.306 & 0.749 / 0.343 \\
\bottomrule
\end{tabular}
\end{table}

\paragraph{(2) Rank-budget merge --- worst-concept.} $\gamma$-cap's worst-concept captured energy collapses to $\sim$0.008--0.030 (it starves a concept) while \gm{} holds $\sim$0.53--0.59; the out-of-objective worst-concept DINO-I advantage is positive at every $k$ and \emph{grows with rank} (Table~\ref{app:bb_merge}), matching the SD1.5 rank-dependence of App.~D$'$.

\begin{table}[h]\centering\small
\caption{SDXL rank-budget merge, \gm{} vs.\ $\gamma$-cap (same $\mathbf{Q}_i$). Worst-concept captured energy $\Delta$ and worst-concept DINO-I $\Delta$ at rank 8 and rank 16. (BB)}
\label{app:bb_merge}
\begin{tabular}{@{}rrrr@{}}
\toprule
$k$ & $\Delta$ captured & $\Delta$ worst-DINO (r8) & $\Delta$ worst-DINO (r16) \\
\midrule
2 & $+0.53$--$0.54$ & $+0.040$ & $+0.099$ \\
3 & $+0.54$--$0.55$ & $+0.072$ & $+0.079$ \\
4 & $+0.55$--$0.56$ & $+0.068$ & $+0.111$ \\
\bottomrule
\end{tabular}
\end{table}

\paragraph{(3) Composition all-present.} The $k{=}3$ visible-starvation win reproduces: on \texttt{dog+sunglasses+teapot} (8 seeds, $r'{=}4$), \gm{} all-present $1.00$ vs.\ $\gamma$-cap $0.75$ (rank 8) / $0.875$ (rank 16); easy floored pairs (\texttt{dog+sunglasses}, \texttt{dog+watercolor}) tie at $1.00$. \textbf{Verdict: E1 = GO} --- worst-concept identity advantage and all-present advantage are same-sign and comparable-magnitude to SD1.5 on every axis; the effect is not SD1.5-specific.

\begin{figure}[h]\centering
\includegraphics[width=\columnwidth]{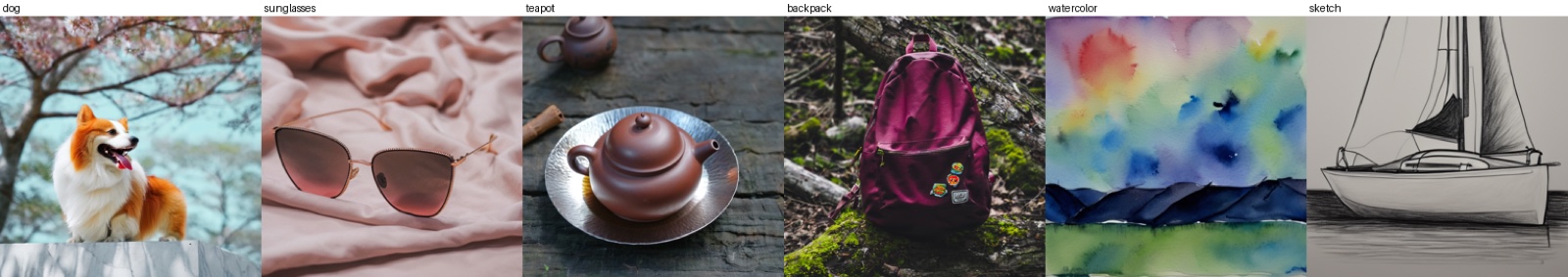}
\caption{Single-concept personalization on \textbf{SDXL~1.0} (rank 16): reductive PaRa reaches SD1.5-level fidelity on objects and styles. (BB)}
\label{app:bb_grid}
\end{figure}

\section{CC. Cross-method comparison vs.\ the additive family (full)}
End-to-end bake-off on SDXL, same backbone / data / DreamBooth prompts, 8 seeds. Each method uses its native adapter applied as a weight modification on the \texttt{to\_q/k/v/out.0} Linears for an apples-to-apples test: \textbf{\gm{}} (reductive adapter + closed-form GeoMerge), \textbf{naive LoRA-sum} (standard PEFT LoRA, summed deltas --- the universal baseline), \textbf{Orthogonal Adaptation} (Po et al.; LoRA with frozen orthonormal $A$ on disjoint per-layer subspaces; faithful reimpl), and \textbf{ZipLoRA} (Shah et al.; learned per-channel mergers $m_1{\odot}W_1{+}m_2{\odot}W_2$ + $|m_1{\cdot}m_2|$ disjointness, 250-step merger; faithful reimpl). Source: \texttt{results/e2\_bakeoff.json}, \texttt{results/e2\_ziplora.json}.

\paragraph{Honesty caveat.} ZipLoRA here is \textbf{our faithful reimplementation}: the official \texttt{mkshing/ziplora-pytorch} trainer is pre-PEFT and does not run on our pinned \texttt{diffusers 0.31}, so we reimplemented the merger exactly (per-channel $m_1/m_2$ + $|m_1{\cdot}m_2|$ disjointness, 250 steps). \textbf{Read ZipLoRA numbers as ``vs.\ our ZipLoRA reimplementation,'' not as a comparison to the authors' exact pipeline.} The naive-sum and Orthogonal-Adaptation comparisons are clean.

\paragraph{Results.} Full per-task worst-concept fidelity and all-present in Table~\ref{app:cc_full}. \textbf{(i)} On \texttt{dog+sunglasses} naive LoRA-sum catastrophically drops a concept (all-present $0.00$); \gm{} never does (all-present $1.00$ on all four tasks). \textbf{(ii)} On worst-concept fidelity \gm{} ties-or-wins on $\sim$2.5--3 of 4 tasks (decisively on \texttt{dog+sunglasses}), with two honest counterexamples: \texttt{dog+backpack} worst-DINO-I ($0.209$ vs.\ naive $0.254$) and \texttt{teapot+sketch} worst-CLIP-I ($0.672$ vs.\ naive $0.715$). \textbf{(iii)} On content+style (the additive family's home turf) no method dominates --- even our ZipLoRA reimpl is lowest on \texttt{dog+watercolor} ($0.621$). \textbf{Verdict: competitive tie} --- a uniform robustness + closed-form (no per-pair learned coefficient) edge, not a domination. ZipLoRA composition samples in Fig.~\ref{app:cc_zip}.

\begin{table}[h]\centering\small
\setlength{\tabcolsep}{3.5pt}
\caption{Cross-method worst-concept fidelity (min over the two concepts) and all-present, SDXL, 8 seeds. \textbf{Bold} = best per task-block; \underline{underline} = \gm{} loss. ``---'' = not measured for that method. (CC)}
\label{app:cc_full}
\begin{tabular}{@{}llccc@{}}
\toprule
task & method & w.CLIP-I & w.DINO-I & all-pres. \\
\midrule
\multirow{3}{*}{dog+sungl.} & \gm{} & \textbf{0.665} & \textbf{0.219} & \textbf{1.00} \\
 & naive-sum & 0.579 & 0.117 & 0.00 \\
 & OrthAdapt & 0.646 & 0.173 & 1.00 \\
\midrule
\multirow{3}{*}{dog+backp.} & \gm{} & \textbf{0.731} & \underline{0.209} & 1.00 \\
 & naive-sum & 0.650 & \textbf{0.254} & 1.00 \\
 & OrthAdapt & 0.724 & 0.199 & 1.00 \\
\midrule
\multirow{4}{*}{dog+water.} & \gm{} & \textbf{0.651} & \textbf{0.189} & 1.00 \\
 & naive-sum & 0.647 & 0.166 & 1.00 \\
 & OrthAdapt & \textbf{0.651} & 0.185 & 1.00 \\
 & ZipLoRA & 0.621 & --- & 1.00 \\
\midrule
\multirow{4}{*}{teapot+sk.} & \gm{} & \underline{0.672} & 0.190 & 1.00 \\
 & naive-sum & \textbf{0.715} & \textbf{0.195} & 1.00 \\
 & OrthAdapt & 0.707 & 0.167 & 1.00 \\
 & ZipLoRA & 0.714 & --- & 1.00 \\
\bottomrule
\end{tabular}
\end{table}

\begin{figure}[h]\centering
\includegraphics[width=0.49\columnwidth]{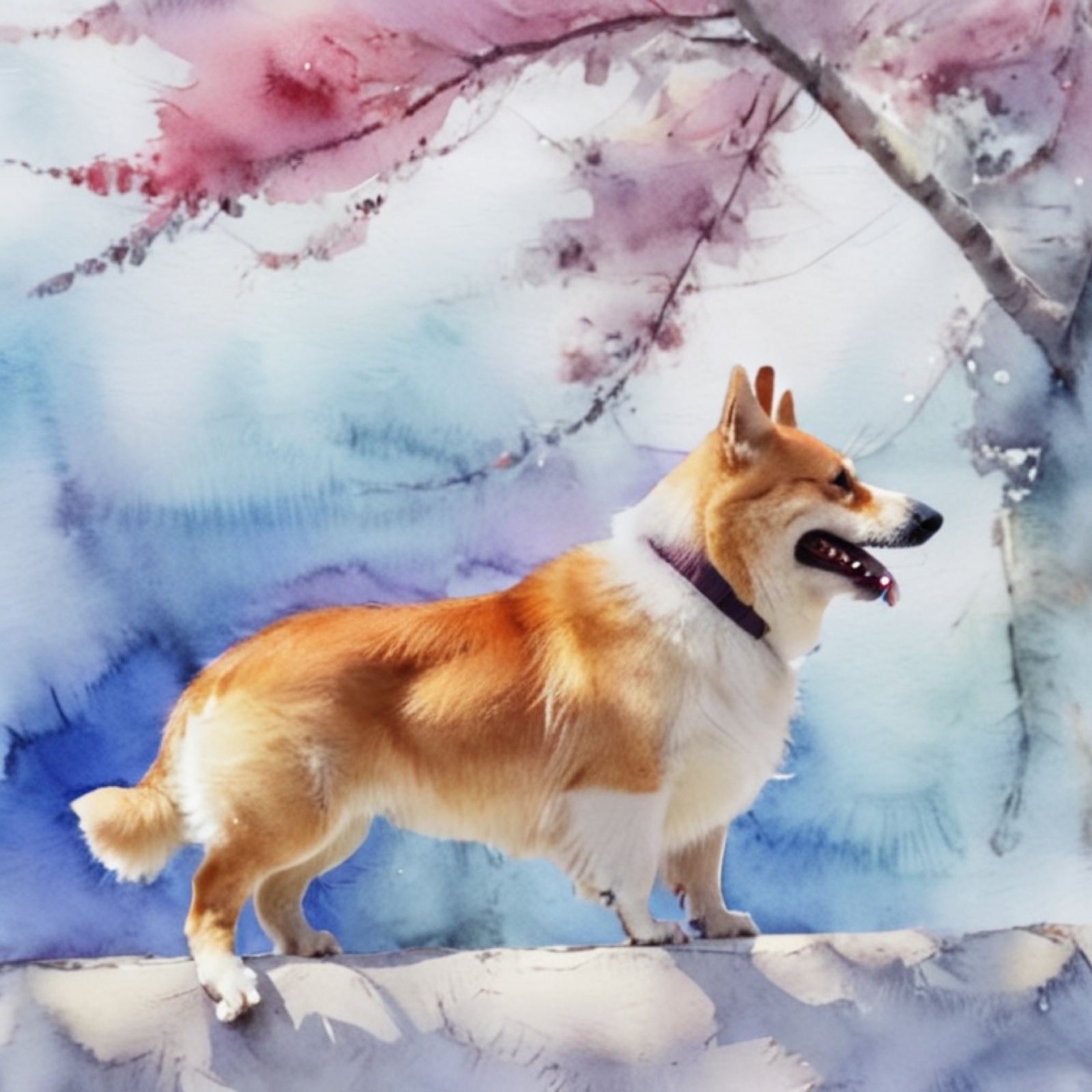}\hfill
\includegraphics[width=0.49\columnwidth]{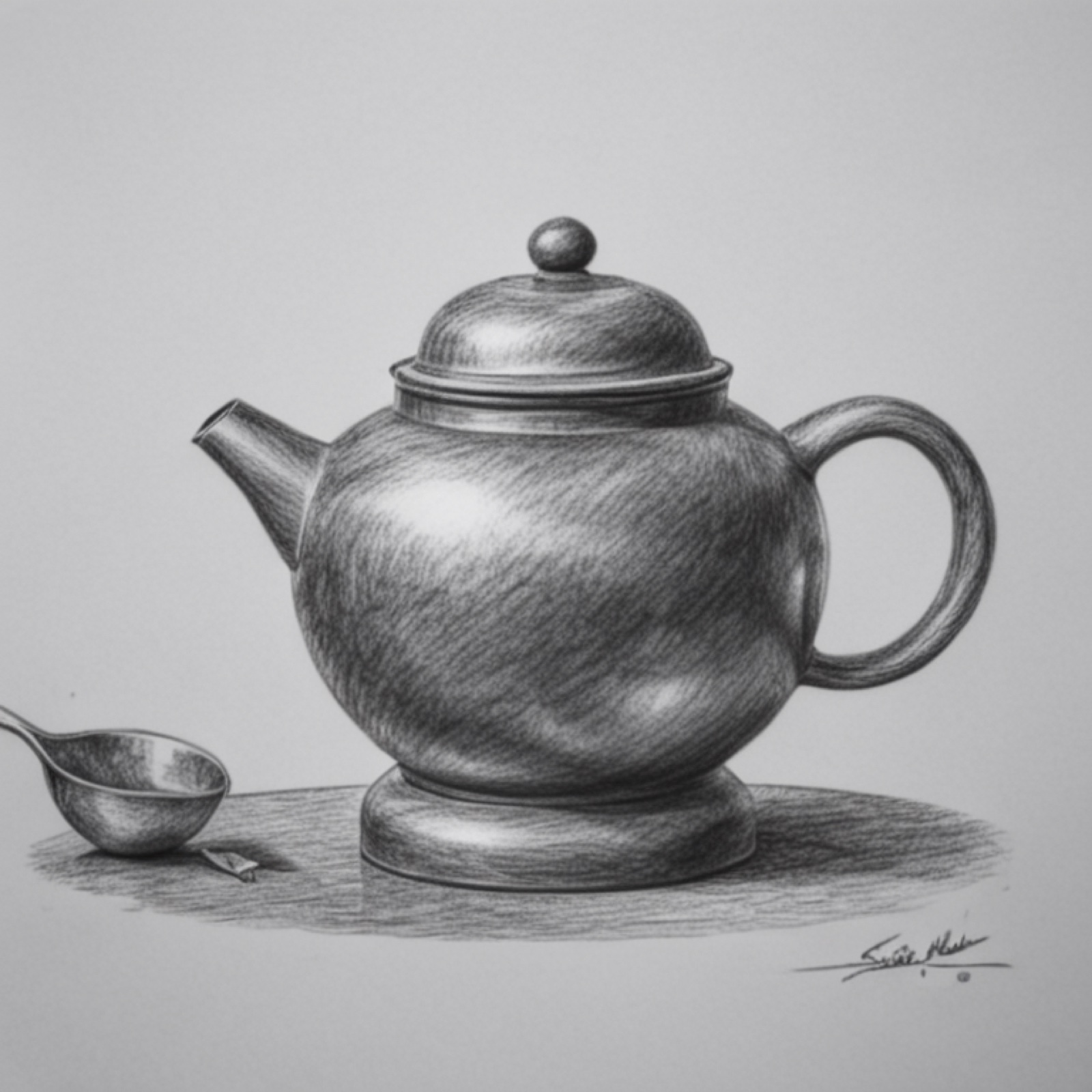}
\caption{ZipLoRA (our faithful reimpl) composition samples on content+style tasks (\texttt{dog+watercolor}, \texttt{teapot+sketch}); the additive family's home turf, where no method dominates. (CC)}
\label{app:cc_zip}
\end{figure}

\section{DD. Composition breadth (full)}
24 pre-registered compositions (10 obj+obj, 8 content+style, 4 $k{=}3$, 2 $k{=}4$) $\times$ 24 seeds, tight budget $r'{=}4$, SD1.5; paired per-seed $\Delta$ (geo all-present $-$ $\gamma$-cap all-present) with seed-bootstrap 95\% CIs, aggregated by combo-bootstrap. \textbf{Pre-registered criterion (locked, not moved post-hoc): E3 = GO iff \gm{} wins worst-case all-present on $>\!60\%$ of combos AND the aggregate 95\% CI excludes 0.} Source: \texttt{results/r5\_e3\_composition.json}.

\paragraph{Outcome --- NO-GO (borderline).} The CI conjunct \emph{passes} (all-present $\Delta\,{+}0.082$, CI $[+0.016,+0.148]$; worst-concept CLIP-I $\Delta\,{+}0.021$, CI $[+0.009,+0.034]$ --- both exclude 0) but the win-fraction conjunct \emph{fails}: \gm{} wins $14/24 = 58\%$, below the $60\%$ bar. The compound criterion therefore fails; \textbf{we did not relax $60\%$ to $58\%$.} Honest reading: a small but statistically-significant aggregate advantage, present in a bare majority of combos, with 2 significant-positive and 1 significant-negative cases (Table~\ref{app:dd}).

\begin{table}[h]\centering\small
\caption{Per-combination all-present $\Delta$ (\gm{} $-$ $\gamma$-cap), 24 seeds; SIG $=$ seed-bootstrap CI excludes 0. Aggregate at bottom. (DD)}
\label{app:dd}
\resizebox{\columnwidth}{!}{%
\begin{tabular}{@{}lrl@{}}
\toprule
combination & $\Delta$ all-pres. & note \\
\midrule
sunglasses+watercolor & $+0.500$ & \textbf{SIG+} \\
dog+sunglasses+teapot & $+0.375$ & \textbf{SIG+} \\
rc\_car+backpack & $+0.208$ & \\
dog+sungl.+backp.+teapot & $+0.208$ & \\
sunglasses+teapot & $+0.167$ & \\
backpack+teapot & $+0.167$ & \\
rc\_car+sunglasses & $+0.167$ & \\
dog+teapot+candle+sungl. & $+0.167$ & \\
candle+sketch & $+0.125$ & \\
dog+sunglasses+backpack & $+0.125$ & \\
dog+backpack & $+0.083$ & \\
dog+teapot & $+0.083$ & \\
teapot+sketch & $+0.083$ & \\
backpack+watercolor & $+0.042$ & \\
dog+sungl. / sungl.+backp. / & \multirow{2}{*}{$0.000$} & \multirow{2}{*}{floored} \\
\;dog+water. / dog+sketch / \ldots & & \\
sunglasses+backpack+teapot & $-0.042$ & \\
dog+teapot+candle & $-0.208$ & \\
\textbf{dog+candle} & $\mathbf{-0.292}$ & \textbf{SIG--} \\
\midrule
\textbf{aggregate} & $\mathbf{+0.082}$ & \textbf{CI [+0.016,+0.148]} \\
win fraction & $14/24$ & $58\%$ ($<60\%$) \\
\bottomrule
\end{tabular}}
\end{table}

\section{EE. C1 training-geometry stress sweep (full)}
Last-chance stress test of C1 (gauge-free Stiefel training), on SDXL, dog concept, 500 steps, target loss 0.09: high rank $\{16,32\}\times$ aggressive LR $\{2{\times}10^{-4},10^{-3}\}\times$ 2 seeds, comparing vanilla PaRa (free $\mathbf{B}$, orthonormalized in forward) vs.\ \gm{}'s Stiefel-$\mathbf{Q}$ + \texttt{geoopt} RiemannianAdam ($\mathrm{cond}(\mathbf{B})\equiv1$ by construction). \textbf{Pre-registered: any regime where Stiefel measurably beats vanilla on optimization/quality $\Rightarrow$ cement C1; full parity $\Rightarrow$ cut C1 to a remark.} Source: \texttt{results/e4\_c1stress.json}.

\begin{table}[h]\centering\small
\caption{C1 stress sweep (mean over 2 seeds). The conditioning \emph{claim} holds and scales with stress, but yields \emph{no} measurable optimization/quality benefit: vanilla reaches equal-or-lower final loss with equal-or-faster convergence and never diverges. (EE)}
\label{app:ee}
\resizebox{\columnwidth}{!}{%
\begin{tabular}{@{}lccc@{}}
\toprule
regime & cond$(\mathbf{B})$ van/geo & final loss van/geo & steps van/geo \\
\midrule
R16 lr2e-4 & 1.09 / 1.0 & .098 / .104 & 421 / 422 \\
R16 lr1e-3 & \textbf{1.67} / 1.0 & .096 / .103 & \textbf{267} / 421 \\
R32 lr2e-4 & 1.13 / 1.0 & .098 / .105 & 421 / 421 \\
R32 lr1e-3 & \textbf{1.90} / 1.0 & .096 / .105 & 421 / 421 \\
\bottomrule
\end{tabular}}
\end{table}

\paragraph{Verdict --- C1 = CUT.} The conditioning claim is real and scales (vanilla cond$(\mathbf{B})$ drifts $1.09{\to}1.90$; Stiefel stays $1.0$), but it buys nothing measurable: in \emph{every} regime vanilla reaches slightly \emph{lower} final loss, converges as-fast-or-faster (R16 lr1e-3: 267 vs.\ 421 steps), with identical seed variance ($\pm0.005$), and never diverges --- cond $\approx1.9$ is still well-conditioned. This is the 4th consistent parity finding (3$\times$ SD1.5 + this SDXL stress). Per the locked rule we demote C1 to a one-paragraph remark in the main text and rest the contribution on C2; the Stiefel form is reported as a clean, cost-free, guaranteed-conditioning alternative, not a source of empirical gain.

\section{FF. Non-strawman in-family baselines (full)}
Addresses cold-review W3 (``$\gamma$-cap is hard truncation, so its worst-concept starvation is by construction''). Same trained $\mathbf{Q}_i$, tight budget $r'{=}4$, four ways to synthesize a rank-$r'$ subspace: \textbf{$\gamma$-cap} (concat+QR+truncate; hard reference), \textbf{proportional} (each concept gets $r'/k$ of its own top directions, union orthonormalized --- ``allocate-then-truncate''), \textbf{round-robin energy-balanced} (greedy: repeatedly add the best new direction of the currently-starved concept --- the strongest hand-balancing heuristic), and \textbf{\gm{}} (closed-form optimal). 12 combos $\times$ 12 seeds; \gm{} compared to the \emph{best} balanced baseline per combo $=\max$(proportional, round-robin), i.e.\ the baselines' best shot (anti-strawman). Source: \texttt{results/r6\_e6a\_baselines.json}.

The balanced baselines \emph{do} neutralize $\gamma$-cap's starvation (worst-concept captured energy: $\gamma$-cap ${\approx}0.008$ starved; proportional / round-robin ${\approx}0.25$ balanced; \gm{} ${\approx}0.29$ optimal). Yet \gm{} still wins the out-of-objective metric (Table~\ref{app:ff}).

\begin{table}[h]\centering\small
\caption{\gm{} vs.\ the \emph{best} balanced same-family baseline per combo, 12 combos $\times$ 12 seeds, paired combo-bootstrap CI. \gm{} significantly improves worst-concept identity beyond mere balancing; the all-present difference is not significant (reported honestly). (FF)}
\label{app:ff}
\resizebox{\columnwidth}{!}{%
\begin{tabular}{@{}lrl@{}}
\toprule
metric & mean $\Delta$ (geo $-$ best-bal.) & 95\% CI / wins \\
\midrule
worst-concept DINO-I & $+0.043$ & $[+0.029,+0.056]$, 11/12 \\
all-present & $+0.035$ & $[-0.055,+0.118]$, 5/12 (n.s.) \\
\bottomrule
\end{tabular}}
\end{table}

Per-combo worst-DINO $\Delta$ (geo $-$ best-balanced): $+0.063$ (dog+sun), $+0.081$ (teapot+candle), $+0.076$ (dog+watercolor), $+0.054$ (sun+watercolor), $+0.043$ (rc\_car+backpack), $+0.036$ (dog+sun+teapot)$\ldots$; only \texttt{dog+backpack} ties ($-0.002$); honest all-present loss on \texttt{dog+teapot+candle} (geo $0.25$ vs.\ balanced $0.58$). \textbf{Verdict: E6a = GO-strong} --- the closed-form optimality measurably beats even the strongest hand-balancing heuristic on worst-concept identity; the advantage is not by-construction. Modest ($+0.043$), significant, robust --- consistent with the paper's ``real but modest edge'' theme.

\section{GG. Reachable-weight merge objective: closed form + robustness (full)}
Addresses cold-review W2 (``optimal w.r.t.\ a self-chosen proxy''). We derive and test a more principled \emph{reachable-weight} objective.

\paragraph{Objective and closed form.} Minimize the $\mathbf{W}_0$-weighted reconstruction of each concept's reduction,
\begin{align*}
f(\mathbf{P})&=\sum_i w_i\,\|(\mathbf{I}{-}\mathbf{P})\mathbf{W}_0-(\mathbf{I}{-}\mathbf{P}_i)\mathbf{W}_0\|_F^2\\
&=\sum_i w_i\,\|(\mathbf{P}_i{-}\mathbf{P})\mathbf{W}_0\|_F^2,
\end{align*}
with $\mathbf{P}=\mathbf{Q}\mathbf{Q}^\top$ a rank-$r'$ projector. Let $\mathbf{M}=\mathbf{W}_0\mathbf{W}_0^\top$ (PSD), $\mathbf{R}=\sum_i w_i\mathbf{P}_i$, $W=\sum_i w_i$. Since $(\mathbf{P}_i{-}\mathbf{P})$ is symmetric,
\begin{align*}
f &=\textstyle\sum_i w_i\tr((\mathbf{P}_i{-}\mathbf{P})\mathbf{M}(\mathbf{P}_i{-}\mathbf{P}))\\
&=\textstyle\sum_i w_i\tr(\mathbf{P}_i\mathbf{M}\mathbf{P}_i)\\
&\qquad\textstyle-2\sum_i w_i\tr(\mathbf{P}\mathbf{M}\mathbf{P}_i)+W\tr(\mathbf{P}\mathbf{M}\mathbf{P})\\
&= C-2\tr(\mathbf{P}\mathbf{M}\mathbf{R})+W\tr(\mathbf{P}\mathbf{M}\mathbf{P}).
\end{align*}
With $\mathbf{P}=\mathbf{Q}\mathbf{Q}^\top$, $\mathbf{Q}^\top\mathbf{Q}=\mathbf{I}$: $\tr(\mathbf{P}\mathbf{M}\mathbf{P})=\tr(\mathbf{Q}^\top\mathbf{M}\mathbf{Q})$ and $\tr(\mathbf{P}\mathbf{M}\mathbf{R})=\frac12\tr(\mathbf{Q}^\top(\mathbf{M}\mathbf{R}{+}\mathbf{R}\mathbf{M})\mathbf{Q})$ (a scalar equals its transpose). Hence $f=C-\tr(\mathbf{Q}^\top[\mathbf{M}\mathbf{R}{+}\mathbf{R}\mathbf{M}{-}W\mathbf{M}]\mathbf{Q})$, and minimizing $f$ $\Leftrightarrow$ maximizing $\tr(\mathbf{Q}^\top\mathbf{G}\mathbf{Q})$ over orthonormal $\mathbf{Q}$ with $\mathbf{G}=\mathbf{M}\mathbf{R}+\mathbf{R}\mathbf{M}-W\mathbf{M}$ (symmetric). By Ky Fan, $\mathbf{P}^\star=$ top-$r'$ eigenvectors of $\mathbf{G}$ (per layer, with that layer's $\mathbf{W}_0$). \textbf{Sanity:} $\mathbf{M}{=}\mathbf{I}\Rightarrow\mathbf{G}{=}2\mathbf{R}{-}W\mathbf{I}\Rightarrow$ top-$r'(\mathbf{R})=$ \gm{}. $\square$

\paragraph{Result (SD1.5, 12 combos $\times$ 12 seeds).} The $\mathbf{W}_0$-weighted optimum selects a genuinely different subspace (mean principal angle $42.6^\circ$ vs.\ bare \gm{}) but the image metrics are statistically indistinguishable: worst-concept DINO-I $\Delta\,{-}0.006$ (CI $[-0.023,+0.010]$), all-present $\Delta\,{-}0.035$ (CI $[-0.125,+0.062]$); mixed per-combo (better on \texttt{dog+teapot+candle} all-present $0.58$ vs.\ $0.25$, worse on the two $k{=}4$ combos), netting parity. Source: \texttt{results/r6\_e6b\_w0objective.json}. \textbf{Verdict: E6b = parity} --- the conclusion is robust to a more principled, reachable-weight-aware objective; we keep the simpler bare \gm{}. This is an honest robustness check, not a new contribution.

\section{II. Positioning: where \sys{} sits among manifold-aware PEFT}
Table~\ref{tab:cut} (moved here for space) summarizes the gap: prior manifold-aware PEFT treats the gauge of \emph{additive} (or orthogonal-transform) adapters during single-adapter \emph{training}; the \emph{restriction/projection} formulation and the geometry of \emph{merging} are untouched.

\begin{table}[t]
\centering
\caption{Where \sys sits. Prior manifold-aware PEFT treats the gauge of \emph{additive} (or orthogonal-transform) adapters during single-adapter \emph{training}; the \emph{restriction/projection} formulation and the geometry of \emph{merging} are untouched. Merge: $^{h}$ heuristic, $^{\star}$ closed-form optimal (Prop.~\ref{prop:merge}).}
\label{tab:cut}
\small
\setlength{\tabcolsep}{2.4pt}
\begin{tabular}{@{}lcccc@{}}
\toprule
Method & Adapter & Manifold & Train & Merge \\
\midrule
RiemannLoRA & additive $\B\mathbf{A}$ & fixed-rank & \checkmark & \\
Stiefel-LoRA & additive & Stiefel & \checkmark & \\
StelLA & additive $USV^\top$ & Stiefel$^2$ & \checkmark & \\
OFT/BOFT/OFTv2 & orth.\ transf. & orth.\ group & \checkmark & \\
OSRM/LoRI/LEGO & additive $\B\mathbf{A}$ & --- & & \checkmark$^{h}$ \\
\textbf{\sys} & \textbf{restriction} & \textbf{Grassmann} & \checkmark & \checkmark$^{\star}$ \\
\bottomrule
\end{tabular}
\end{table}

\section{JJ. Main-text tables moved to the appendix}
Table~\ref{tab:merge} (worst-concept captured energy under a rank budget, the C result in tabular form) and Table~\ref{tab:sdxl} (SDXL rank-16 worst-concept DINO-I by concept count, the BB result in tabular form) are cited from the main text and reproduced here.

\begin{table}[t]\centering\small
\caption{Worst-concept captured energy under a rank budget $r'<\sum_i r_i$ (real adapters, independent init). Full sweep and the oracle-ordering fairness check in App.~C, O, X.}
\label{tab:merge}
\begin{tabular}{@{}rrrrrr@{}}
\toprule
$k$ & $\sum r_i$ & $r'$ & \textsc{GeoMerge} & $\gamma$-cap & $\Delta$ \\
\midrule
2 & 16 & 8 & 0.549 & 0.015 & $+0.534$ \\
3 & 24 & 16 & 0.728 & 0.029 & $+0.699$ \\
4 & 32 & 16 & 0.582 & 0.029 & $+0.554$ \\
6 & 48 & 24 & 0.608 & 0.043 & $+0.565$ \\
8 & 64 & 32 & 0.626 & 0.057 & $+0.569$ \\
\bottomrule
\end{tabular}
\end{table}

\begin{table}[t]\centering\small
\caption{SDXL~1.0 replication (rank 16): worst-concept DINO-I, \textsc{GeoMerge} vs.\ $\gamma$-cap (same $\Q_i$), by concept count. The out-of-objective worst-case identity advantage reproduces and grows with rank, as on SD1.5. Full results App.~BB.}
\label{tab:sdxl}
\begin{tabular}{@{}rrrr@{}}
\toprule
$k$ & \textsc{GeoMerge} & $\gamma$-cap & $\Delta$ worst-DINO-I \\
\midrule
2 & 0.723 & 0.624 & $+0.099$ \\
3 & 0.563 & 0.484 & $+0.079$ \\
4 & 0.477 & 0.366 & $+0.111$ \\
\bottomrule
\end{tabular}
\end{table}

\section{HH. Proof of Proposition~1 and merge pseudocode}
Full proof of the closed-form optimal merge (Prop.~1 of the main text), moved here for space; the statement and its consequences are in the main text.

\begin{proof}
For any orthogonal projection $\PP$ of rank $r'$, $\tr(\PP)=r'$ and $\PP^2=\PP$, so for each $i$,
\begin{align*}
\|\PP-\PP_i\|_F^2 &= \tr(\PP) + \tr(\PP_i) - 2\tr(\PP\PP_i)\\
&= r' + r_i - 2\,\tr(\PP\PP_i).
\end{align*}
Summing with weights, $\sum_i w_i\|\PP-\PP_i\|_F^2 = C - 2\,\tr\!\big(\PP\sum_i w_i\PP_i\big) = C - 2\,\tr(\PP\M)$, where $C=\sum_i w_i(r'+r_i)$ is independent of $\PP$. Minimizing the objective is therefore equivalent to
\[
\max_{\PP^2=\PP=\PP^\top,\ \rank(\PP)=r'} \tr(\PP\M).
\]
Writing $\PP=\mathbf{V}\mathbf{V}^\top$ with $\mathbf{V}\in\St(d,r')$ gives $\tr(\PP\M)=\tr(\mathbf{V}^\top\M\mathbf{V})$. By Ky Fan's maximum principle~\citep{fan1949theorem}, $\max_{\mathbf{V}^\top\mathbf{V}=\Id_{r'}}\tr(\mathbf{V}^\top\M\mathbf{V})=\sum_{j=1}^{r'}\lambda_j$, attained when $\col(\mathbf{V})$ is the span of the top $r'$ eigenvectors of $\M$, i.e.\ $\PP=\mathbf{U}_{r'}\mathbf{U}_{r'}^\top$. Uniqueness of the maximizing subspace holds iff there is an eigengap, $\lambda_{r'}>\lambda_{r'+1}$.
\end{proof}

\begin{algorithm}[t]
\caption{\textsc{GeoMerge}: optimal projection-adapter merge}
\label{alg:merge}
\textbf{Input}: concept frames $\{\Q_i\in\St(d,r_i)\}_{i=1}^k$, weights $\{w_i>0\}$, target rank $r'$\\
\textbf{Output}: merged frame $\Q^\star\in\St(d,r')$
\begin{algorithmic}[1]
\STATE Form $\mathbf{C}=[\sqrt{w_1}\,\Q_1,\ \dots,\ \sqrt{w_k}\,\Q_k]\in\R^{d\times\sum_i r_i}$
\STATE Compute $\M=\mathbf{C}\mathbf{C}^\top=\sum_i w_i\Q_i\Q_i^\top$ \quad(or SVD of $\mathbf{C}$)
\STATE Eigendecompose $\M=\mathbf{U}\Lambda\mathbf{U}^\top$, $\lambda_1\ge\cdots\ge\lambda_d$
\STATE \textbf{return} $\Q^\star\leftarrow\mathbf{U}_{r'}$ (top-$r'$ eigenvectors)
\end{algorithmic}
\end{algorithm}

\section{Honest summary}
The optimal-merge contribution (C2) is \textbf{provably correct and dramatically better in subspace / captured-energy terms} (C, H, X), with a clean controllable-weight capability (F, R), order-invariance (E, Q), and it \textbf{reproduces on a second backbone, SDXL~1.0} (BB). Against the additive-family merges practitioners use it is \textbf{more robust (never the catastrophic concept-dropout of naive summation) and tuning-free (no per-pair learned coefficients), while competitive --- not dominant} (CC), with two honestly-reported per-task losses. The image-metric / composition win is \textbf{small, significant-but-modest, and regime-dependent}: the composition advantage is significant in aggregate but holds on only a bare majority (58\%) of combinations (DD, borderline NO-GO under a pre-registered $60\%$ bar we did not relax), and the \textbf{generative floor} mutes it where the base model renders both concepts unaided (D, Z). The training-geometry contribution (C1) is \textbf{cut}: across an SDXL rank/LR stress sweep the Stiefel parameterization guarantees cond$(\mathbf{B}){=}1$ but yields no measurable optimization or quality benefit (EE, 4th consistent parity), so we keep it only as a clean, cost-free alternative. Net: a \emph{principled-method + thorough, honest analysis} contribution centered on the provably-optimal, cross-backbone, robust-and-tuning-free merge --- with negatives (composition breadth, no additive-family domination, C1 null) reported as such, not an empirical-SOTA claim.

\clearpage
\section{Additional Controls}
\label{app:owed}

Protocol and readout for the controls summarised in \S\ref{sec:exp}. All of them
use the independently initialised concept bases $\Q_i$ (mean pairwise subspace
overlap $0.0144$, near the random-subspace floor $r/d$; App.~T), not the
shared-initialisation batch whose $0.929$ overlap we correct in App.~B.

\begin{figure}[!t]\centering
\includegraphics[width=\columnwidth]{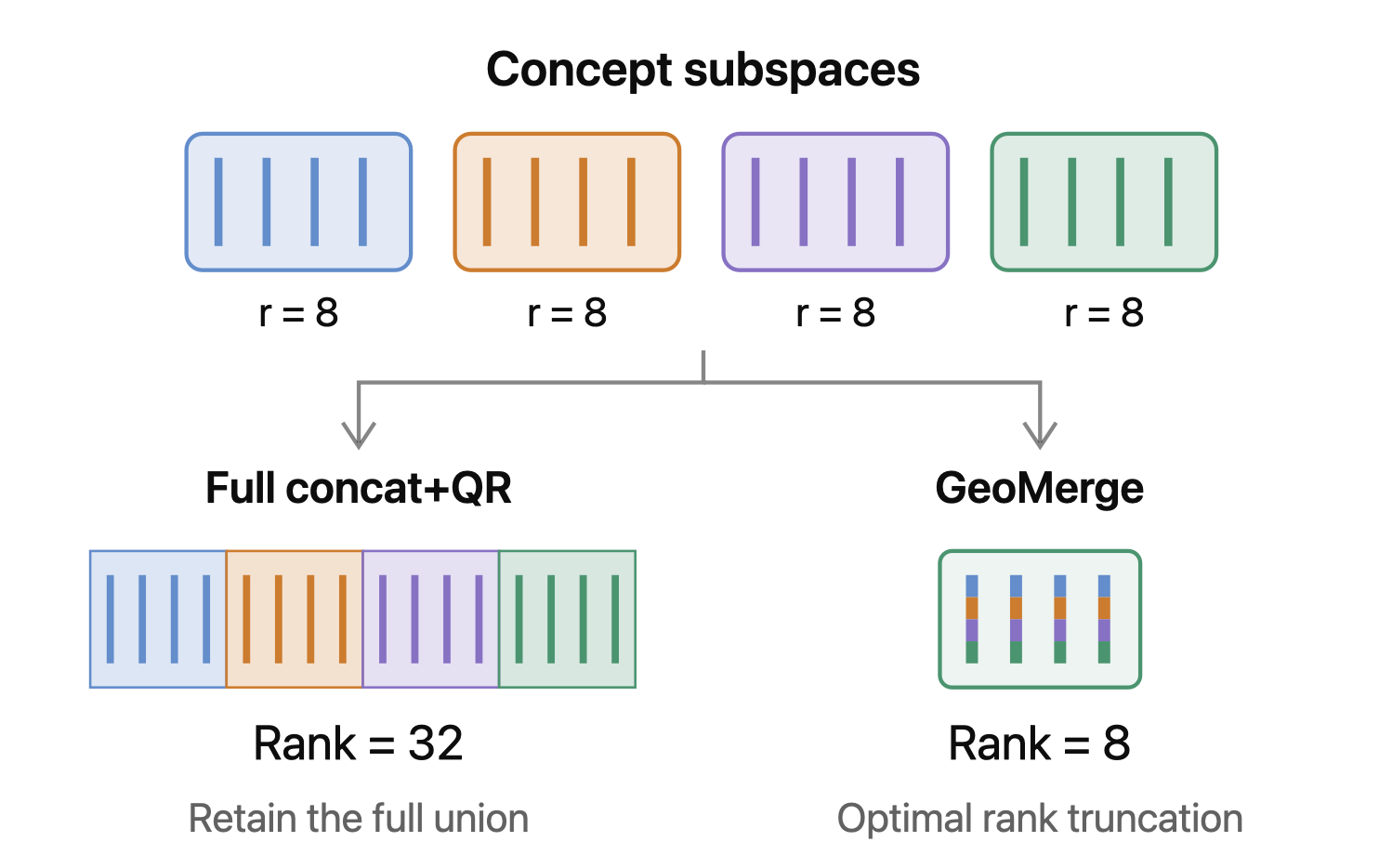}
\caption{What the rank budget buys. Unconstrained concatenate-and-QR retains the
full union of the concept subspaces and so carries rank $\sum_i r_i$;
\textsc{GeoMerge} keeps the energy-optimal rank-$r'$ truncation of the weighted
projector sum, mixing directions from every adapter at a quarter of the rank.
The image-level comparison is below.}
\label{fig:fullbudget}
\end{figure}

\paragraph{Random $r'$-subspace.} An $r'$-dimensional subspace drawn uniformly
from $\mathrm{span}\{\Q_i\}$, scored exactly as \textsc{GeoMerge} is scored, over
12 combinations $\times$ 12 render seeds. This isolates whether anything beyond
``stay inside the union of the concept subspaces'' is doing work. Worst-concept
captured energy $0.183$ and worst-concept DINO-I $0.361$, against $0.254$ and
$0.413$ for \textsc{GeoMerge} under the identical protocol. The random subspace
clears $\gamma$-cap ($0.007$ / $0.327$) but, on DINO-I, lands inside the band of
the tuned balanced baselines of App.~FF ($0.357$, $0.369$): the union
constraint alone accounts for most of what those baselines achieve, and the
remaining gap to \textsc{GeoMerge} is what the energy-optimal truncation adds.

\paragraph{Max-min allocation.} Allocating the budget so as to maximise the
\emph{minimum} per-concept captured energy, rather than the weighted total, then
rendering under the same prompts and seeds: worst-concept DINO-I $0.408$ against
$0.413$ for \textsc{GeoMerge}. The two are tied at this resolution. We read this
as the balance property being reachable by more than one rule, consistent with
our withdrawal of the claim that optimality \emph{causes} balance
(\S\ref{sec:merge}); it does not favour either rule on identity.

\paragraph{Weights and eigengaps.} Across the configurations of
Table~\ref{tab:order} and App.~C the realised normalised weights lie in
$[0.21,0.29]$ at $k{=}4$, with a median relative eigengap
$(\lambda_{r'}-\lambda_{r'+1})/\lambda_1$ of $0.018$. Re-running with equal
weights costs $0.006$ worst-concept DINO-I; $\pm10\%$ perturbations of the
weights move it between $-0.009$ and $+0.003$. The merge is therefore not
sensitive to the weight setting over this range, and the per-concept weight is a
usable knob rather than a tuned quantity.

\paragraph{Full-budget concatenate-and-QR.} Concatenate-and-QR at
$r'=\sum_i r_i$ with no truncation, against budgeted \textsc{GeoMerge}, under
identical prompts and seeds (Figure~\ref{fig:fullbudget}). At $k{=}2$
unconstrained concatenation is slightly ahead on worst-concept DINO-I
($0.581$ vs.\ $0.574$ on SD1.5; $0.691$ vs.\ $0.683$ on SDXL). At $k{=}4$
budgeted \textsc{GeoMerge} is ahead on worst-concept DINO-I ($0.402$ vs.\
$0.371$ on SD1.5; $0.466$ vs.\ $0.438$ on SDXL) and on all-present ($0.604$
vs.\ $0.563$; $0.750$ vs.\ $0.708$), at one quarter of the concatenation rank.
\textbf{This does not establish that a rank budget is necessary}, and we scope
the contribution to the rank-budgeted regime accordingly. What the cap limits is
real independently of the image metrics: an uncapped merge removes up to
$\sum_i r_i$ directions per layer from $\W_0$---at $k{=}8$, $r{=}8$ that is $64$
of the $d{=}320$ row space---and the per-layer cap is PaRa's own design
parameter, not ours.

\paragraph{CustomConcept101 subset.} The breadth protocol of App.~DD (tight
budget, paired bootstrap) on a CustomConcept101 subset, 40 combinations
$\times$ 24 seeds: aggregate all-present $\Delta\,{+}0.061$ ($95\%$ CI
$[+0.014,+0.108]$), with \textsc{GeoMerge} ahead on $26/40$ ($65\%$) of
combinations. The $>\!60\%$ criterion of App.~DD was pre-registered for the
original eight-concept pool, which returned $14/24$ ($58\%$); the wider pool is
reported as an extension of scope and \emph{not} as retrospective satisfaction
of that criterion.

\paragraph{Intervals for the cross-method table.} Eight-seed $95\%$ bootstrap
interval half-widths for Table~\ref{tab:crossmethod} run $0.014$--$0.037$ on
CLIP-I and $0.016$--$0.041$ on worst-concept DINO-I. Every sub-$0.01$ gap in
that table therefore has a paired interval containing zero: at this evaluation
scale none of those differences is evidence of superiority, which is why we
describe the comparison as ``comparable'' rather than as greater robustness.

\paragraph{Per-method cost accounting.} Naive LoRA summation, Orthogonal
Adaptation and ZipLoRA each train $23.4$M parameters per concept against
\sys's $11.7$M, all for $500$ optimiser steps per concept; ZipLoRA additionally
fits a $250$-step merger at merge time, while the other three require no
further optimisation. The comparison therefore holds the per-concept training
budget fixed rather than the parameter count.

\clearpage
\section{Qualitative Composition Panel}
\label{app:gallery}
\begin{figure}[!t]\centering
\includegraphics[width=\columnwidth]{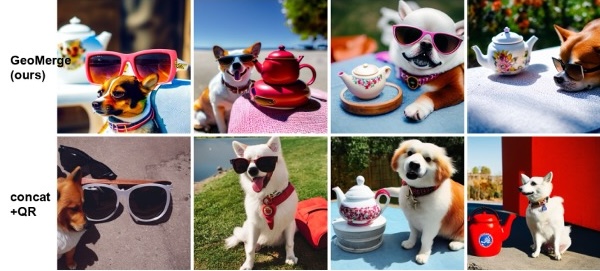}
\caption{\textbf{Qualitative example} of composition under a tight budget ($k{=}3$, $r'{=}4$). Concatenate-and-cap drops the adapter that falls past the cap; \sys\ keeps all three. Same seeds and prompt throughout; further samples in the extended version.}
\label{fig:gallery}
\end{figure}

  \makeatletter
\@ifundefined{isChecklistMainFile}{
  \newif\ifreproStandalone
  \reproStandalonetrue
}{
  \newif\ifreproStandalone
  \reproStandalonefalse
}
\makeatother

\ifreproStandalone
\documentclass[letterpaper]{article}
\usepackage[submission]{aaai2027}
\setlength{\pdfpagewidth}{8.5in}
\setlength{\pdfpageheight}{11in}
\frenchspacing

\begin{document}
\fi
\setlength{\leftmargini}{20pt}
\makeatletter\def\@listi{\leftmargin\leftmargini \topsep .5em \parsep .5em \itemsep .5em}
\def\@listii{\leftmargin\leftmarginii \labelwidth\leftmarginii \advance\labelwidth-\labelsep \topsep .4em \parsep .4em \itemsep .4em}
\def\@listiii{\leftmargin\leftmarginiii \labelwidth\leftmarginiii \advance\labelwidth-\labelsep \topsep .4em \parsep .4em \itemsep .4em}\makeatother

\setcounter{secnumdepth}{0}
\renewcommand\thesubsection{\arabic{subsection}}
\renewcommand\labelenumi{\thesubsection.\arabic{enumi}}

\newcounter{checksubsection}
\newcounter{checkitem}[checksubsection]

\newcommand{\checksubsection}[1]{%
  \refstepcounter{checksubsection}%
  \paragraph{\arabic{checksubsection}. #1}%
  \setcounter{checkitem}{0}%
}

\newcommand{\checkitem}{%
  \refstepcounter{checkitem}%
  \item[\arabic{checksubsection}.\arabic{checkitem}.]%
}
\newcommand{\question}[2]{\normalcolor\checkitem #1 #2 \color{blue}}
\newcommand{\ifyespoints}[1]{\makebox[0pt][l]{\hspace{-15pt}\normalcolor #1}}

\section*{Reproducibility Checklist}

\vspace{1em}
\hrule
\vspace{1em}


\checksubsection{General Paper Structure}
\begin{itemize}

\question{Includes a conceptual outline and/or pseudocode description of AI methods introduced}{(yes/partial/no/NA)}
yes

\question{Clearly delineates statements that are opinions, hypothesis, and speculation from objective facts and results}{(yes/no)}
yes

\question{Provides well-marked pedagogical references for less-familiar readers to gain background necessary to replicate the paper}{(yes/no)}
yes

\end{itemize}
\checksubsection{Theoretical Contributions}
\begin{itemize}

\question{Does this paper make theoretical contributions?}{(yes/no)}
yes

	\ifyespoints{\vspace{1.2em}If yes, please address the following points:}
        \begin{itemize}

	\question{All assumptions and restrictions are stated clearly and formally}{(yes/partial/no)}
	yes

	\question{All novel claims are stated formally (e.g., in theorem statements)}{(yes/partial/no)}
	yes

	\question{Proofs of all novel claims are included}{(yes/partial/no)}
	yes

	\question{Proof sketches or intuitions are given for complex and/or novel results}{(yes/partial/no)}
	yes

	\question{Appropriate citations to theoretical tools used are given}{(yes/partial/no)}
	yes

	\question{All theoretical claims are demonstrated empirically to hold}{(yes/partial/no/NA)}
	yes

	\question{All experimental code used to eliminate or disprove claims is included}{(yes/no/NA)}
	yes

	\end{itemize}
\end{itemize}

\checksubsection{Dataset Usage}
\begin{itemize}

\question{Does this paper rely on one or more datasets?}{(yes/no)}
yes

\ifyespoints{If yes, please address the following points:}
\begin{itemize}

	\question{A motivation is given for why the experiments are conducted on the selected datasets}{(yes/partial/no/NA)}
	yes

	\question{All novel datasets introduced in this paper are included in a data appendix}{(yes/partial/no/NA)}
	NA

	\question{All novel datasets introduced in this paper will be made publicly available upon publication of the paper with a license that allows free usage for research purposes}{(yes/partial/no/NA)}
	NA

	\question{All datasets drawn from the existing literature (potentially including authors' own previously published work) are accompanied by appropriate citations}{(yes/no/NA)}
	yes

	\question{All datasets drawn from the existing literature (potentially including authors' own previously published work) are publicly available}{(yes/partial/no/NA)}
	yes

	\question{All datasets that are not publicly available are described in detail, with explanation why publicly available alternatives are not scientifically satisficing}{(yes/partial/no/NA)}
	NA

\end{itemize}
\end{itemize}

\checksubsection{Computational Experiments}
\begin{itemize}

\question{Does this paper include computational experiments?}{(yes/no)}
yes

\ifyespoints{If yes, please address the following points:}
\begin{itemize}

	\question{This paper states the number and range of values tried per (hyper-) parameter during development of the paper, along with the criterion used for selecting the final parameter setting}{(yes/partial/no/NA)}
	partial

	\question{Any code required for pre-processing data is included in the appendix}{(yes/partial/no)}
	yes

	\question{All source code required for conducting and analyzing the experiments is included in a code appendix}{(yes/partial/no)}
	yes

	\question{All source code required for conducting and analyzing the experiments will be made publicly available upon publication of the paper with a license that allows free usage for research purposes}{(yes/partial/no)}
	yes

	\question{All source code implementing new methods have comments detailing the implementation, with references to the paper where each step comes from}{(yes/partial/no)}
	partial

	\question{If an algorithm depends on randomness, then the method used for setting seeds is described in a way sufficient to allow replication of results}{(yes/partial/no/NA)}
	yes

	\question{This paper specifies the computing infrastructure used for running experiments (hardware and software), including GPU/CPU models; amount of memory; operating system; names and versions of relevant software libraries and frameworks}{(yes/partial/no)}
	partial

	\question{This paper formally describes evaluation metrics used and explains the motivation for choosing these metrics}{(yes/partial/no)}
	yes

	\question{This paper states the number of algorithm runs used to compute each reported result}{(yes/no)}
	yes

	\question{Analysis of experiments goes beyond single-dimensional summaries of performance (e.g., average; median) to include measures of variation, confidence, or other distributional information}{(yes/no)}
	yes

	\question{The significance of any improvement or decrease in performance is judged using appropriate statistical tests (e.g., Wilcoxon signed-rank)}{(yes/partial/no)}
	partial

	\question{This paper lists all final (hyper-)parameters used for each model/algorithm in the paper’s experiments}{(yes/partial/no/NA)}
	partial

\end{itemize}
\end{itemize}
\ifreproStandalone
\end{document}
\fi
}
\makeatother

\end{document}